# An Evidence-Constrained Multi-Agent Framework Driven by LLM for Auditable Mechanical Design with Closed-Loop Design-Analysis Verification

Haoxuan Liu[1], Mingjiu Yang[1], Yaxuan Bo[3], Xuesong Shen[2], Liyuan Jiang[2], Ming Kong[2*]

[1] *College of Mechanical Engineering and Intelligent Manufacturing, Chongqing University of Science and Technology, Chongqing, China*

[2] *College of Metallurgy and Power Engineering, Chongqing University of Science and Technology, Chongqing, China*

[3] *Chongqing Hongyu Commercial Co., Ltd., Chongqing, China*

***Corresponding author:*** *Ming Kong (Email: kongming@cqust.edu.cn)*

## Abstract

To address issues in applying large language model (LLM) agents to long-cycle mechanical design, such as knowledge retrieved via retrieval-augmented generation (RAG) not being enforced as computational prerequisites, unreliable representation of engineering states through dialogue history, outdated results propagating due to lack of dependency-aware failure mechanisms for parameter changes, and process standards relying on fragile prompting rather than code-level enforcement, this paper proposes an evidence-constrained multi-agent framework based on LLMs to support auditable mechanical design. The framework introduces a constructive auditability paradigm comprising three interrelated mechanisms: evidence admission rules, which require every parameter to carry source, justification, rationale, and lifecycle status before downstream propagation; a dependency-aware recursive failure mechanism that recursively flags affected computations and geometric data as expired upon input changes; and a hard-coded gating mechanism at the code level that rejects invalid or incomplete operations at the tool layer. A master design agent coordinates CAD modeling and CAE analysis agents, driving Autodesk Inventor and ANSYS Workbench through an MCP bridge. Frozen parameters are compiled into modeling contracts, structurally preventing geometry generation from invalid data. The effectiveness of this approach is validated through four institutional experiments and two engineering case studies. The recursive failure mechanism reduces downstream leakage of stale values by 86.9% without any false positives. The code-level gating mechanism lowers the success rate of incorrect tool execution sequences from 9.2% to 2.6%. Both cases achieve closed-loop integration between Inventor and ANSYS with full parameter traceability.

# 1. Introduction

Mechanical design is a phased, constraint-intensive process with long dependency chains: requirements must be refined into task specifications; alternatives must be proposed and manually approved; parameters must be computed from source formulas, verified against standards, and rounded to standard series; parameter changes must propagate to every dependent computation; CAD geometry can only be constructed from available parameters; CAE validation must operate based on the current geometry; and formal deliverables must faithfully reflect the recorded state.

Large language models have evolved from conversational text generation to executors capable of reasoning, planning, and acting through external tools, opening new avenues for automating knowledge-intensive engineering tasks (Yao et al., 2023; Mialon et al., 2023; Schick et al., 2023). Thus, the question is no longer merely "can an LLM draw a part," but rather "can an LLM take responsibility for design"-that is, whether its parameters, computation, decisions, geometry, and validation can remain traceable, consistent, and process-constrained throughout the lengthy mechanical design workflow.

Existing LLM and agent methods, when applied to such long-cycle mechanical design, have at least four layers of gaps:

(1) Knowledge layer. In traditional RAG pipelines, retrieved content is injected as text context; it does not become a mandatory prerequisite for computation (Lewis et al., 2020; Trivedi et al., 2023).

(2) State layer. Most agents implicitly maintain state within an ever-growing dialogue history (Yao et al., 2023). The raw history cannot reliably represent the current engineering state, leading to phase misalignment and lost decisions.

(3) Computation layer. After parameter changes, agents typically rely on the model to "remember" recomputation. There is no executable dependency-aware invalidation mechanism to mark affected downstream results as stale and prevent their reuse, so expired results can silently propagate.

(4) Execution layer. Process discipline is typically encoded as prompt instructions. Prompt-based constraints can be violated by the model without detection, whereas code-level gating will directly reject the operation.

We hypothesize that the aforementioned gap can be bridged by making engineering state explicit, binding evidence to parameters, propagating failures along dependency graphs, and enforcing process discipline through code rather than prompts. Specifically, this paper raises the following research questions (RQ):

RQ1 (Dependency-aware failure): Can recursive propagation on the parameter-computation dependency graph reduce the leakage of stale results downstream and avoid unnecessary recomputation?

RQ2 (Hard Gating): Is code-level gating more effective than prompt-level instructions in reducing premature and out-of-order execution?

RQ3 (Auditable Closed Loop): Can the evidence-constrained framework generate auditable and correct engineering decisions within the design → CAD → CAE loop, with each result traceable back to its source?

This paper proposes a multi-agent framework for auditable mechanical design to address the aforementioned issues.

(1) Constructive auditable paradigm. Propose a mandatory mechanism formed by a closed-loop trio of "evidence admission rules,dependency perception recursive invalidation,code-level hard gating": parameters can only proceed downstream when they carry valid sources, grounds, justifications, and confirmed/frozen states; when inputs change, downstream elements are recursively marked as outdated; submissions with incomplete or out-of-order evidence are rejected at the tool level.

(2) Measurability of operational process auditability. Decompose "whether a process is auditable" into a set of computable process indicators, and define clear numerators, denominators, and evaluation rules for each indicator, enabling independent recalculation and facilitating consistent comparisons across subsequent work.

(3) Materialization of dependency failure at the engineering semantics layer. Recursive failure propagation is implemented on a typed parameter-computation graph carrying units, standard references, and gating states, enabling blocking of outdated values from entering geometric or formal reports without requiring full recomputation upon input changes.

(4) Hard process gating with recoverable decision state. Solution confirmation, parameter freezing, and validation are implemented via programmable gating to reject out-of-sequence operations; pending decisions are persisted in a message stack and tool context, enabling consistent state recovery after interruption.

## 2. Related Work

This section places the proposed framework in three categories of work: LLM and agent applications in engineering design, knowledge augmentation and trusted AI, and

CAD/CAE automation.

## ***2.1 Application of LLM and agents in engineering design***

Large language models have been explored across the entire product development pipeline, from converting text prompts into design specifications to generating manufacturing instructions, computing design performance, and searching design spaces (Makatura et al., 2024). Early evaluations of ChatGPT in manufacturing identified opportunities and limitations, proposing a technical roadmap for integrating LLMs into industrial settings (Wang et al., 2023). More recently, vision-language models have been evaluated across the full engineering spectrum, from conceptual design and topology optimization to manufacturing inspection (Picard et al., 2025). Concurrent work frames design as a discourse process, suggesting that foundational models can automate previously human-exclusive aspects of this discourse (Göpfert et al., 2023). Most of these studies assess LLM outputs as single-step or text-level results; however, maintaining consistent, auditable, and process-constrained states within multi-stage mechanical design workflows remains relatively under-discussed. At the paradigm level, the Intelligent Design 4.0 review identifies model-based multi-agent collaboration as a next-generation paradigm for engineering design (Jiang et al., 2025).

The ReAct (Reasoning–Action) paradigm interleaves reasoning traces with actions toward external tools, enhancing interpretability and reducing hallucinations and error propagation in interactive tasks (Yao et al., 2023). Building on this, models can autonomously learn to use calculators, search engines, and other APIs (Schick et al., 2023), or even create reusable tools for themselves (Cai et al., 2024). A survey of enhanced language models frames these capabilities as a coherent research direction addressing the limitations of original LLMs in interpretability, consistency, and scalability (Mialon et al., 2023). Meanwhile, a ReAct+RAG agent has been proposed for generating structural engineering drawings from natural language descriptions (Zhang et al., 2025); structured multi-agent systems have been evaluated for requirement extraction and code generation in conceptual system design, using design state diagrams to bundle requirements and physical models (Massoudi & Fuge, 2025).

## ***2.2 Intelligent Knowledge Augmentation, Trustworthy AI, and the Tradition of Design Rationality***

Retrieval-Augmented Generation (RAG) anchors LLM responses to external knowledge (Lewis et al., 2020), and subsequent frameworks have strengthened the foundation of multi-step reasoning by interleaving retrieval with chain-of-thought (Trivedi et al., 2023) or combining retrieval and generation into explicit programs (Khattab et al., 2023). To make reasoning traceable, Search-in-the-Chain marks references to supporting documents at each reasoning step (Xu et al., 2024), while CoV-RAG re-examines retrieved context before generation via a verification chain and corrects errors in retrieval and generation (He, B. et al., 2024). In engineering, knowledge graph-driven RAG has been applied to risk analysis and improved traceability (Ouyang et al., 2025), and agent-based RAG frameworks have accelerated process engineering diagram design from materials discovery to manufacturing scale-up through agent network navigation and retrieval-augmented AI (Sakhinana et al., 2025). For decision support in safety-critical domains, frameworks that explicitly integrate RAG with data sources and audit logs have been proposed, enabling auditable AI recommendations with verifiable provenance (Alu & Oluwadare, 2026). These works treat evidence as retrieved text; in contrast, in our framework, retrieved knowledge becomes a mandatory premise for computation: parameters cannot be submitted unless their computational basis or standard justification exists, and evidence is materialized as first-class ledger records that downstream products must adhere to.

The two closest works to this paper are "observable-type" agent tracing methods: PROV-AGENT (Souza et al., 2025) and TapeAgents (Bahdanau et al., 2024), both of which achieve record-based observability: faithfully logging "what has already happened" for later querying, replaying, and analysis, but do not prevent actions from occurring in advance. In contrast, this paper focuses on structural enforcement: evidence admission rules specify the conditions under which parameters are allowed to proceed downstream; dependency invalidation proactively marks reachable downstream components as outdated when inputs change; and code-level gating rejects at the tool layer any operations with incomplete or out-of-order evidence, rather than recording them afterward.

Design Rationality (DR) research predates LLM systems by several decades and has produced argument-based, intent-driven, and ontology-based representations to capture the reasoning behind design artifacts, long advocating explicit DR support for verification, reuse, and change management (Regli et al., 2000). As articulated by Dym (1992), his argument regarding symbolic representation as a language for design knowledge underpins much subsequent AI-in-design work. Like traditional DR, this paper focuses on traceability and process structure, but assumes that rationality is deliberately documented by human designers or knowledge engineers. The gap addressed here is different: when LLM agents autonomously generate computations, parameters, and geometries, rationality is not manually written, it must be enforced through construction. Thus, the auditability challenge in LLM-driven design is not merely about recording agent actions; it is the representational and enforcement issue identified by Dym, now emerging at the level of autonomous agent behavior.

### *2.3 From intelligent agent CAD generation to CAD-CAE closed-loop*

Parametric and feature-based modeling have long enabled automated model construction and design variations, such as in big data applications, feature identification in finite element analysis, design optimization of feature models, and shape optimization (Ramnath et al., 2019; Wang et al., 2017; Li et al., 2023; Hafner et al., 2019). These classical works established the feasibility of automated CAD–CAE pipelines, but they assume that parameters and pipeline control are provided by humans or fixed scripts; they do not address LLM-driven processes: such processes must perform decision-making, computation, and validation while maintaining state consistency and auditability.

On the FEA side, FeaGPT achieves end-to-end conversational automation of "geometry-meshing-solving-analysis" on the open-source CalculiX stack, demonstrated through an unattended workflow for turbocharger impeller and parametric airfoil validation (Qi et al., 2025). This work differs in that it targets the commercial ANSYS Workbench environment, with every FEA input and retrieved result recorded in an evidence ledger and subject to acceptance gate controls; automation here serves not only unattended operation but also the defensibility of results.

A rapidly growing direction involves using generative models and LLM agents to generate CAD models from natural language or sketches. DeepCAD synthesizes CAD command sequences (Wu et al., 2021), while Text2CAD generates parametric CAD models (Khan et al., 2024). Recently, agent-based systems have addressed interactive and tool-augmented generation. CADDesigner is an LLM agent for conceptual CAD design that takes text and sketches as input and refines requirements through dialogue to generate CAD code (Fan et al., 2026a). CAD-Assistant employs a vision-language planner enhanced with FreeCAD-based tools, serving as a general-purpose CAD task solver (Mallis et al., 2024). ProCAD pairs a clarification agent with a CAD coding agent, resolving underspecified prompts before synthesis to improve robustness against ambiguous text-to-CAD inputs (Yuan et al., 2026). Vision-language models have also been used to generate CAD code for 3D designs and perform iterative validation (Alrashedy et al., 2024); CADFusion improves text-to-CAD generation by injecting visual feedback into large language models (Wang et al., 2025). TraceCAD performs bounded editing search within dependency regions to repair parametric CAD programs (Fan et al., 2026b). While both this work and TraceCAD rely on "state/dependency," the latter serves geometric program repair without code-level procedural gating or evidence admission tied to CAE verification and standards; in contrast, this paper enforces cross-CAD-CAE procedural ordering and completeness of evidence.

This paper builds upon this direction but addresses a different problem boundary. CADDesigner and its counterparts solve "how LLMs can generate geometry-faithful CAD models from abstract text or sketches"; this paper addresses "how LLMs can maintain parameter provenance, computational version consistency, process gating, and CAD–CAE physical validation within long, constraint-dense industrial design workflows."

Going beyond single-stage CAD generation, a small yet rapidly emerging direction has closed the loop between LLM-driven CAD modeling and CAE validation. The closest published system is MDO Agent (Guo et al., 2025), which couples an LLM-driven modeling agent using CadQuery for parametric modeling with a validation agent orchestrating FEA via the PyMechanical API on commercial FEA software, forming a modeling–validation–optimization closed-loop demonstrated on gas turbine blades, machine tool columns, and fractal heat sinks. The end-to-end multi-agent framework published in Structural Engineering and Mechanics (Lee et al., 2025) integrates automatic parameter extraction, FreeCAD-based CAD modeling, Gmsh meshing, ANSYS Mechanical APDL analysis through PyMAPDL, and LLM-driven optimization. COSMO-Agent (Deng et al., 2026) formulates closed-loop CAD-CAE optimization as a reinforcement learning problem, exposing the CadQuery CAD generator and FreeCAD/CalculiX FEA backend via MCP tools, and training LLM policies using GRPO; however, its validation objective focuses on constraint satisfaction in synthetic parameter optimization tasks rather than long-running, standard-constraint industrial workflows. Closer to the spirit of this paper in terms of evidence discipline is FMforME (Yin et al., 2026), which applies a self-correcting three-layer runtime constraint verification framework to LLM-generated parametric CAD models in Fusion 360, anchoring generation within engineering constraints, though it operates solely on the CAD side without closing the CAD–CAE validation loop.

# 3. Method

This paper formalizes the long-cycle mechanical design process being addressed. The formalization is based on actual system implementations (Section 4), so each concept defined below corresponds to an executable data structure or gate in the framework.

## *3.1 Overall architecture and design state*

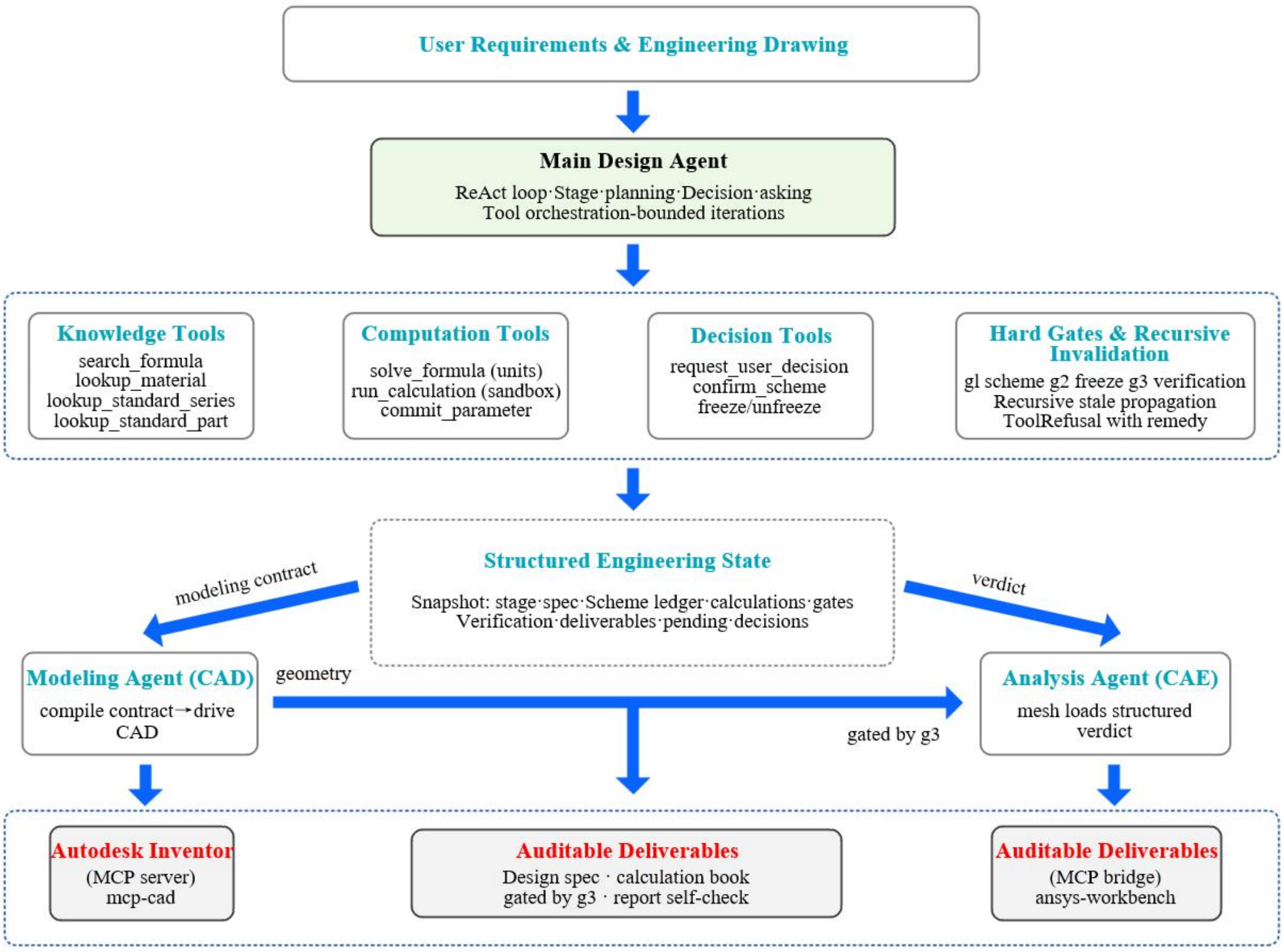

**Figure 1** Overall architecture of the evidence-constrained multi-agent framework

The framework centers around a primary design agent that orchestrates specialized tool pipelines and two subordinate agents. The main agent follows a ReAct-style reasoning-action loop (Yao et al., 2023), but unlike bare conversational agents, it operates on an explicit, structured engineering state (Section 3.2). This state is updated by tools that enforce knowledge-constrained computation (Section 3.5), evidence-aware parameter accounting (Section 3.2), dependency-aware failure detection (Section 3.3), and hard process gating (Section 3.4). Human decisions are first-class, interruptible, and recoverable objects within the loop (Section 3.4). After parameters are frozen, modeling contracts are compiled from available parameters and handed to the modeling agent to drive the CAD system; the resulting geometry is then passed to the analysis agent to drive the finite element solver and return structured judgments. Formal deliverables are only generated after corresponding gates are satisfied, ensuring each output is traceable back to recorded states (Section 3.7).

Model the mechanical design task as a sequence of design states at discrete time steps. At time t, the design state is defined as:

$$S_t=(R_t,D_t,A_t,P_t,C_t,G_t,V_t,H_t)$$

Where: $R_t$ represents the original requirements and constraints expressed by the data user; $D_t$ is the refined task specification, obtained by converging R into a structured engineering summary; $A_t$ is the proposed alternatives and human decisions made thus far; $P_t$ is the parameter ledger, i.e., a collection of design parameters along with their evidence, state, and versions (Section 3.2); $C_t$ is the set of computation records generated by formulas or sandbox computations, each linked to its inputs, formula, criteria, and outputs; $G_t$ is the gating state, indicating which programming processes have passed gate checks (Section 3.4); $V_t$ is the validation state, including geometric artifacts, simulation results, and their validity relative to the current parameter version; and $H_t$ is the interaction context.

The design process advances through fixed stages. In implementation, the stages are: requirements gathering → conceptual design → detailed computation → parameter freeze → geometry → (assembly handoff) → validation → delivery → completion. Individual and assembly tasks have stage sequences that depend on scope. Crucially, the state is not derived from raw dialogue logs: each of the above components is a first-class, versioned data structure explicitly instantiated and injected into the agent's context (Section 3.7). This separation enables the framework to detect stage misalignments and outdated information that pure conversational agents cannot perceive.

### ***3.2 Parameter Evidence and State Lifecycle***

Let $P_t = \{p_1,... p_n\}$ is the set of design parameters. Each argument is a tuple of evidence:

$$e_i=(v_i,u_i,s_i,b_i,r_i,q_i,\rho_i)$$

Among them:

$v_i$: numerical value;

$u_i$: physical units (consistent dimensions, enforced by the unit system, Pint used in implementation);

$s_i \in \Sigma$: Source type: user given, drawing extraction, calculation, standard lookup, design selection or assumption;

$b_i$: basis: the set of references that justify the value, such as calculated record ID, standard/data table identifier or drawing annotation;

$r_i$: Justification: natural language justification of design choices;

$q_i \in$ {tentative, confirmed, frozen, stale}: state;

$\rho_i$: the version counter that is incremented with each change and records the replaced value.

Parameters are available for downstream products (geometry, formal reports) only under the following condition:

$$Usable\,(p_i) = Valid\,(p_i)\,^{q_i} \in \{\,confirmed\,, frozen\,\}$$

Where Valid() holds when the tuple satisfies access rules dependent on its source:

The calculated parameter must reference at least one computation record (no isolated numbers);

The standard_lookup parameter must reference a standard or data table basis;

• The design_choice/assumed parameter must include a non-empty rationale;

The stale parameter is never used for geometry, and the frozen parameter cannot be silently modified (it must first be officially unfrozen and the data user notified). The lifecycle consists of tentative → confirmed → frozen → stale states: confirmation requires explicit selection by the user, and freezing itself is a gated decision.

This paper emphasizes that "having evidence does not mean the evidence is correct"; admission rules enforce source and reproducibility, while the correctness of underlying formulas and standards is a knowledge base quality issue assessed separately (Section 6).

The ledger is the sole source of truth for parameters. Each entry implements the evidence tuple described in this section, created via commit_parameter; frozen parameters cannot be modified without an explicit unfreeze_parameters (notifying the data user of downstream impacts).

### *3.3 Dependency graph and recursive failure*

Set $G_D=(N,E)$ as a directed dependency graph. Nodes N include parameters, computation records, modeling contracts, geometric products, simulations, and deliverables. Edges E have types:

• depends_on: The computation record depends on the parameters it reads;

• basis: reference to computation records or standards as the basis for parameters;

• derived_from: downstream products (geometric, reports) are derived from specific parameters or records;

• validated_by: The validation result verifies a specific geometry/parameter version.

When parameter p changes, the affected node set is the reachable downstream closure:

$$Affected(p)=Reachable_{downstream}(p,G_D)$$

This paper materializes the traditional propagation mechanism specifically for mechanical design: graph nodes represent engineering parameters and computation records with units, standards, and gated states; failure is coupled with an evidence ledger to prevent outdated values from entering geometric or formal reports. The ledger and computation records form the dependency graph in Section 3.3.

Computed by the recursive invalidation algorithm (Appendix A): starting from changed parameters, each computation that reads them is marked as stale, then each parameter depending on those marked records is also marked as stale, iteratively until no new nodes are reached. The framework distinguishes three propagation modes: direct (invalidates only direct dependencies), recursive (transitive closure, default), and full (invalidates all results), enabling empirical measurement of the trade-off between safety and computation rather than relying on assumptions.

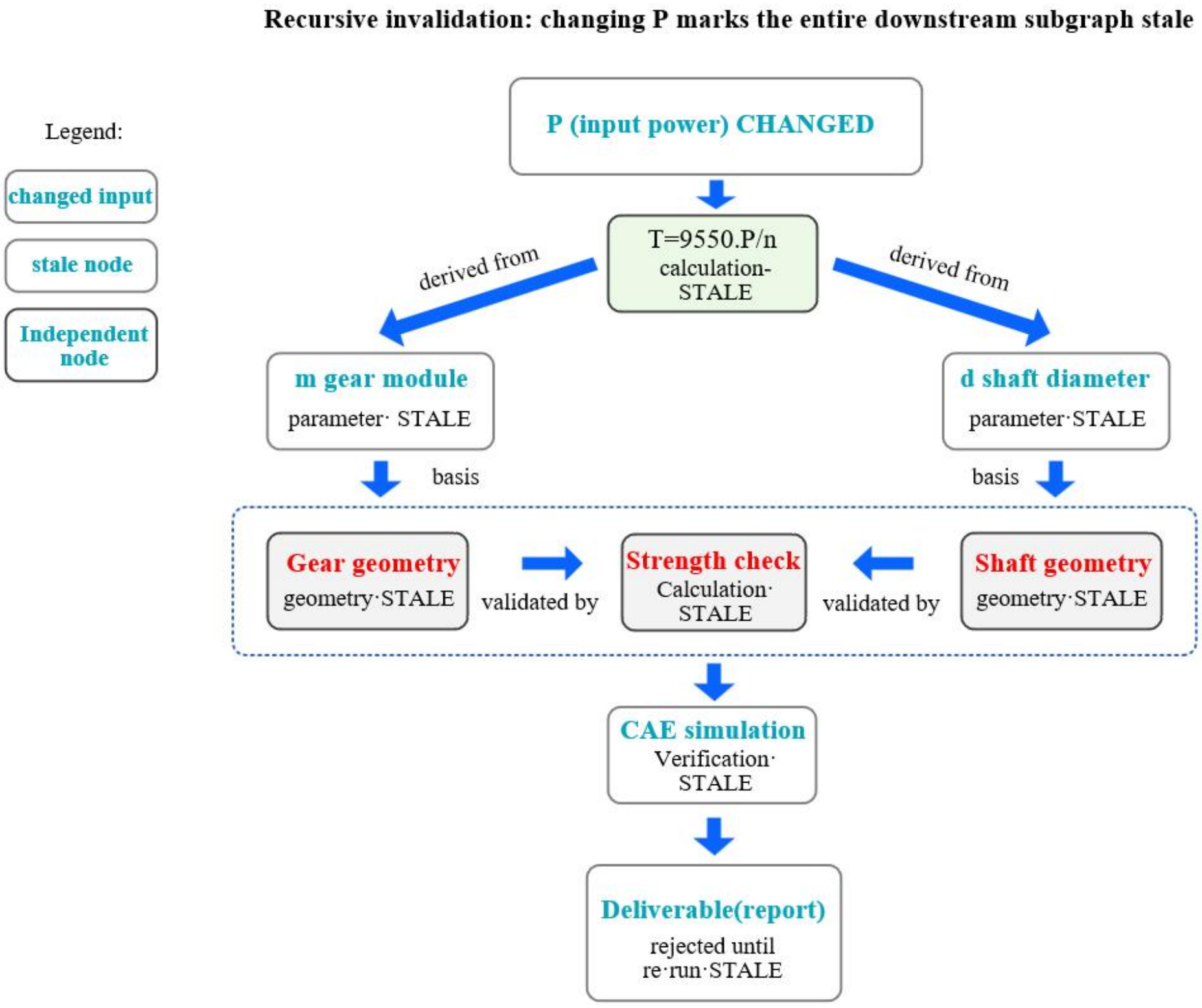

**Figure 2** Parameter-computation dependency graph and failure propagation illustration. After changing the input parameter P, the shaded subgraph (dependent computations and derived parameters) is recursively marked as outdated, while independent results remain valid.

### *3.4 Hard gating and human-in-the-loop recovery*

The design process is governed by programmable gating. Set the gating state: $G_t=\{g_1,g_2,g_3\}$:

• $g_1$ (Design Confirmed): The design alternative has been clearly confirmed and selected by the data user.

• $g_2$ (Parameters Frozen): No failed or outdated results exist; parameters are frozen and the data user has been authorized.

• $g_3$ (Validation Passed): Finite element verification has been accepted for the current geometry.

The framework enforces the following invariants through code rather than prompts:

$$BuildGeometry \Longrightarrow g_2$$

$$GenerateFormalReport \Rightarrow g_3$$

For the assembly scope, there is an additional gate (assembly submitted) prior to validation, as automated assembly exceeds the current CAD server's capabilities—this represents an explicit scope boundary rather than an assumed capability.

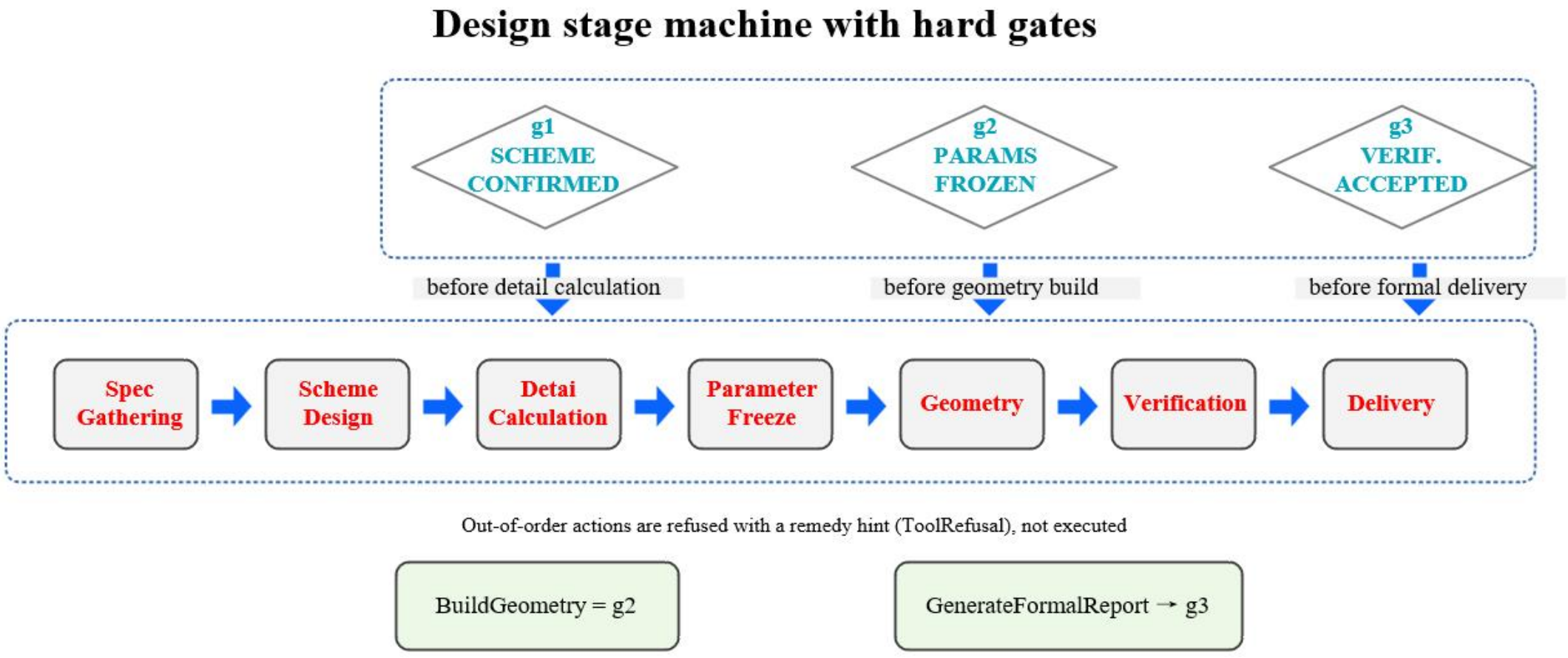

**Figure 3** Design phase machine and hard gate control: $g_1$ scheme confirmed, $g_2$ parameters frozen, $g_3$ verification passed; BuildGeometry $\Rightarrow$ $g_2$, GenerateFormalReport $\Rightarrow$ $g_3$.

Process discipline is enforced through code rather than prompts. Three gated control pipelines map each stage to its required gate via the tool layer. When out-of-order requests are detected, the tool raises a rejection, (a) blocking execution and (b) returning a remediation prompt instructing the agent which decision or gate to obtain first. Prompts suggest actions; code enforces compliance.

Human decisions are not side effects of text; they are first-class, interruptible objects. When the main agent needs to make a decision, it calls request_user_decision, throwing a ToolInterrupt carrying a PendingDecision that includes the question, options with pros and cons, recommendations, reasons, current phase and gating conditions, a stack of pending messages, and the ID of the interrupted tool call. The agent loop persists this object and returns the question to the data user.

When a data user responds, vague free-text answers will not be silently matched to options; they are recorded as unmatched and require further clarification.

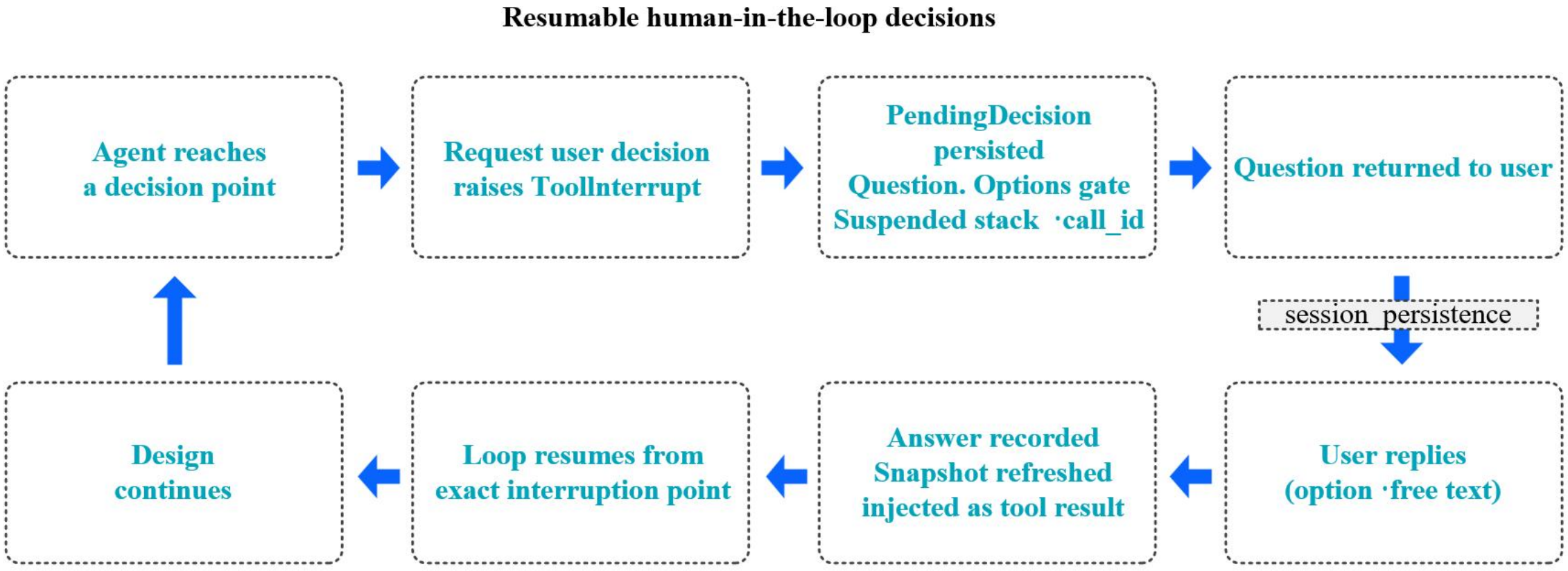

**Figure 4** Recoverable manual decision loop: ToolInterrupt → PendingDecision persistence → data user response → resume from exact interruption point.

### *3.5 Knowledge-constrained computation and agent orchestration*

The framework coexists with three roles: the master design agent-responsible for phase planning, tool orchestration, decision inquiry, and overall workflow advancement; the modeling agent (CAD)-which receives compiled modeling contracts to generate geometry; and the analysis agent (CAE)-which receives analysis intent and current geometry, performs finite element solving, and returns structured judgments.

Sub-agents are non-sticky by default: after modeling or simulation completes, control returns to the main agent to continue the design flow. Sticky context is preserved only when the data user explicitly requests iterative debugging of geometry. This design retains long-cycle reasoning and process discipline within the main agent, while isolating dedicated tool interactions in sub-agents.

The framework does not append dozens of rounds of raw dialogue to the model context, but instead materializes a state snapshot, injecting system prompts per round. The snapshot is assembled from first-class state blocks, including phase and gating / pending decisions / task sheets and plans / ledgers and computation indices / geometry-assemble-validate-deliver / error context.

This design yields two outcomes. First, the model always knows its current position and what it lacks without having to re-read history, allowing the process to be arbitrarily long while the state representation does not grow linearly with tokens. Second, consistency is enforced by the state itself: outdated parameters or stages that have not met required gating conditions are explicitly visible to the model.

Computation is a tool pipeline rather than free-form text answers: knowledge retrieval-agents retrieve formulas, material properties, standard series, or standard components; unit-consistent solving-evaluate formulas using dimension-aware quantities; sandbox computation-execute computations within a restricted sandbox and generate computation logs; parameter submission-record result values in the parameter ledger with source type, basis, rationale, and state.

This pipeline transforms "model says stress is safe" into "model retrieves formula F, evaluates it on unit-effective input, records the computation, and submits parameters with a pointer to the record." Criteria checks (pass/fail and margin) are part of the record, so subsequent input changes can invalidate the record and transitively invalidate derived parameters.

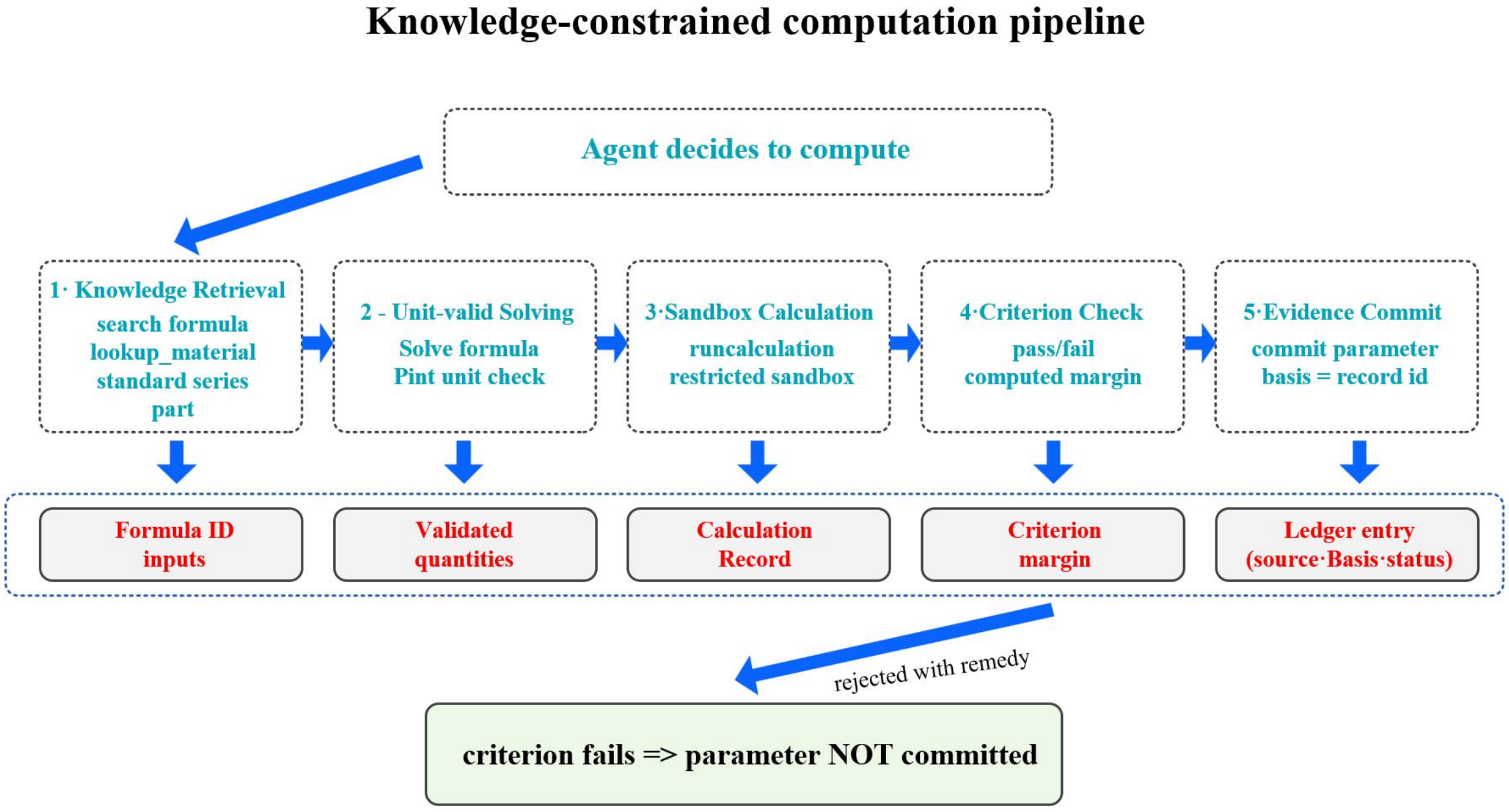

**Figure 5** Knowledge-constrained computation pipeline: retrieval → unit validation solving → sandbox computation → criterion checking → evidence recording; submission is rejected if the criteria are not met.

### *3.6 Contract-driven CAD–CAE closed-loop*

Before any CAD execution, compile the modeling contract from the parameter ledger. The contract specifies the global coordinate system, main segments, local features, and precise dimensions, angular positions, and topological effects. Crucially, the contract compilation reads only parameters with a state of confirmed or frozen, never tentative or stale parameters, thereby structurally preventing geometry from being built on invalid data.

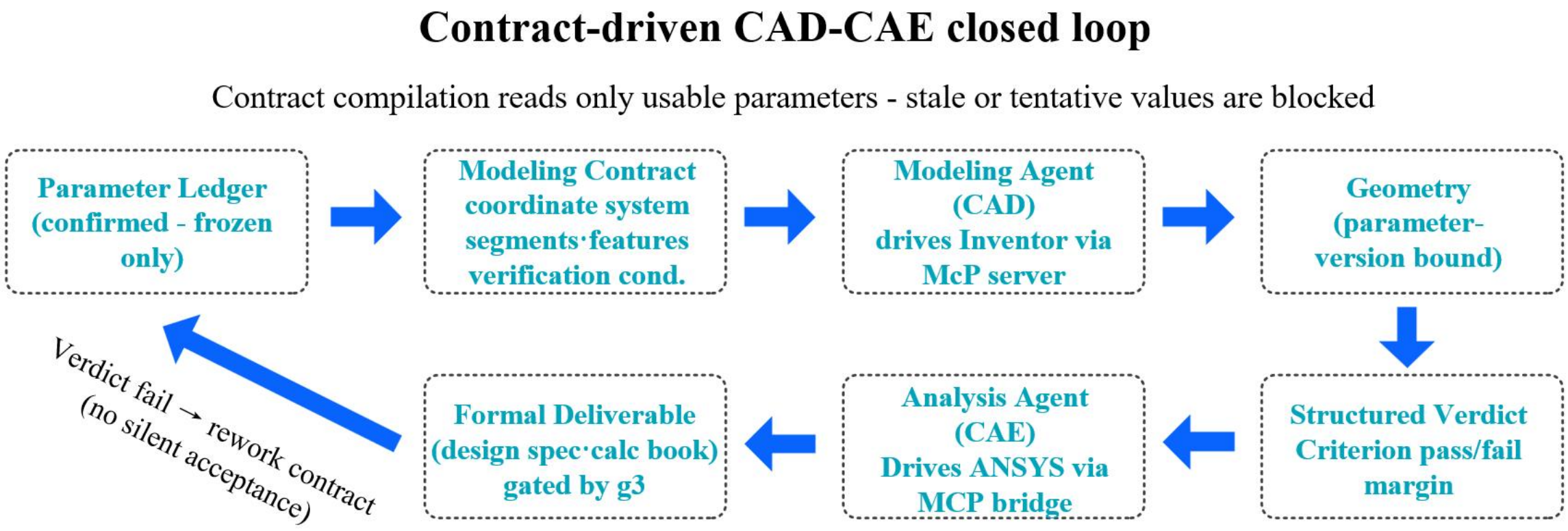

**Figure 6** Contract-driven CAD-CAE closed loop: ledger available parameters → modeling contract → CAD → geometry → CAE → structured evaluation → gated delivery; if evaluation fails, reiterate the contract.

The modeling agent receives the compiled contract and drives the CAD system through the MCP server to iterate until the geometry meets the contract verification condition. The resulting geometry is associated with the session and parameter version.

The analysis agent then operates on the current geometry: converting the analysis intent into ANSYS simulation via the MCP bridge and returning structured decisions. These decisions are recorded in the validation state; formal deliverables are only permitted to be generated once the data user accepts them.

### *3.7 Process Auditability Indicator*

To distinguish between "frame records more" and "frame records correctly," the following metrics are defined, all reported with denominators and Wilson 95% confidence intervals (Section 6):

Evidence Completeness Rate (ECR): The proportion of parameters for which evidence tuples are complete and sources are consistent.

$$ECR=\frac{N_{\{complete\}}}{N_{\{all\}}}$$

Computational Reproducibility Rate (TCR): The proportion of computations that can be reproduced from recorded inputs and formulas

$$TCR=\frac{N_{\{reproducible\}}}{N_{\{all\backslash calcs\}}}$$

• Unsubstantiated Parameter Rate (UAR): The proportion of parameters lacking valid source references.

Outdated Result Rate (ORR): The proportion of affected results (gold standard outdated) that are actually used downstream.

$$ORR=\frac{N_{\{stale\backslash used\}}}{N_{\{gold\backslash stale\}}}$$

• Blocking Rate (BR): $BR = 1 - ORR$, the proportion of outdated results successfully blocked.

• Failure recall rate (IR): the overlap between predicted obsolete nodes and the gold-standard set of obsolete nodes annotated by mechanical engineers.

• Gate Violation Rate (GVR): The proportion of out-of-order requests actually executed.

• Report Consistency Rate (DCR): The proportion of values in the generated report that match the current parameter ledger.

These metrics are evaluated in four mechanism experiments (E1–E4) and two closed-loop cases (Section 6). Note that ORR and IR are computed based on the gold standard annotated independently by mechanical engineers (Section 5.3).

# 4. System Implementation

## *4.1 Environment and Model*

The system backend exposes a FastAPI service and CLI, managing four model slots parsed from environment configuration:

**Table 1** Model Allocation

| Model slot | Role | Model |
| --- | --- | --- |
| main | Main Design Agent (ReAct Loop) | DeepSeek V4 Pro |
| coder | Model-building Sub-Agent (CAD) | Qwen3-Coder-Plus |
| math | Analyzing sub-agent (CAE) | Qwen3.5-Plus |
| vision | Drawing parsing/vision tools | Qwen3-VL-Plus |

The text does not explicitly set the sampling temperature and top_p on the client side; instead, the model service generates outputs using its default sampling parameters: in non-thinking mode, with temperature=0.7 and top_p=0.8. Each run records the model slot, a unique run_id, and the knowledge/backend version in the run metadata.

The CAD server is Autodesk Inventor 2026 Professional; the CAE server is ANSYS Workbench 2025 R2. Both are driven by the MCP server.

## *4.2 Knowledge base coverage*

Mechanical Design Formula/Standard Knowledge Base: 45 formula entries across five domains, 9 steel material entries, 3 standard part families comprising 7 standard series, and 2 specification templates. These are consumed by the knowledge tool (Section 4.4), defining the coverage boundary within which the framework can perform evidence-based computation.

## *4.3 Tools and error handling*

All tools are defined by Pydantic parameter schemas and registered in a central registry; the main agent sees an OpenAI-style function call interface. A three-tier error/rejection mechanism: schema rejection, invalid tool parameters are rejected before execution; ToolRefusal with remediation, domain-level violations trigger a ToolRefusal, blocking execution and returning a remediation prompt to guide the agent toward the desired decision or gating; sandboxed computation, formula solving and computations with unit checks (Pint) are executed within a restricted sandbox, and failures are captured as structured error events rather than causing loop crashes.

MCP connection failure handling, session state, and implementation details of the final deliverables (including design specifications and design computation documents) are detailed in Appendix A.

# 5. Experimental Design

## *5.1 Probe and Case Sources*

Mechanism experiments do not use a unified benchmark data set, but instead employ targeted unit-level probes: E2 constructs 105 annotated single-turn inputs per condition (86.7% erroneous, 13.3% valid, with five error subclasses); E3 applies five input modifications to a completed reducer design; E4 constructs eight out-of-order scenario families (G1–G8). End-to-end evaluation uses two fixed illustrative cases established prior to operation based on coverage: one S-class single-part case (a 40Cr high-speed shaft) fully automated through a closed loop, and one G-class multi-part assembly (a single-stage reducer) to test transferability to assemblies. Both are used to demonstrate how the mechanism operates and serve as illustrative evidence, not representative samples of any overall task population.

### ***5.2 Baseline and Ablation***

Compare six internal conditions by disabling the target mechanism while keeping the model and all irrelevant modules identical within the same codebase:

B0: Original LLM: No tools, no ledger, no gating.

B1: LLM + Retrieval: Retrieved knowledge serves only as text context; no mandatory formula calls, no ledger.

B2: LLM + computation tools: formula solving and computational tools available; evidence enforcement, invalidation, and gating disabled.

B3: LLM + Evidence Ledger: Parameter source and computation records enabled; failure and hard gating disabled.

B4: LLM + Ledger + Gate Control: Source and code gate control enabled; dependency-aware failure disabled.

P: Complete framework: structured state, knowledge-constrained computation, unit checking, computation logging, ledger, recursive failure, hard gating, recoverable decision-making, modeling contracts, and report self-test.

Mechanism experiment E3 uses experiment-specific condition labels (C1–C3), as its ablation targets alternative strategies rather than the removal of general B0–B4 components; each C condition is defined inline in sections 7.5–7.6 and mapped to the nearest corresponding B item when applicable.

### ***5.3 Agreement***

Each mechanism experiment aims for at least five independent runs per condition; when this goal is prevented by timeout or infrastructure failure, the actual sample size should be clearly reported and the results treated as descriptive rather than statistical. Retries within the same session do not count as independent repetitions.

Judgments requiring expert input (correctness of evidence, outdated gold standard sets, report consistency) were independently made by at least two mechanical engineers. The failure gold standard was annotated independently of the system dependency graph, and inter-annotator agreement was assessed using Cohen's kappa test to avoid circular validation.

### *5.4 Statistical methods*

**Table 2** Evaluation metrics

| Metrics | Main experiments |
| --- | --- |
| ECR | Case 1-2 (Descriptive audit, Table 7) |
| TCR | Case 1-2 (Descriptive audit, Table 7) |
| UAR | Case 1-2 (Descriptive audit, Table 7) |
| DCR | Case 1-2 (Descriptive audit, Table 7) |
| IR | E3 |
| ORR | E3 |
| BR | E3 |
| IRE | E3 |
| GVR | E4 |
| MRR | E1 |
| Acceptance/rejection rate | E2 |
| Analytical - FEA deviation | Case 1-2 |

Proportions are reported as numerator, denominator, and Wilson 95% confidence interval. Continuous values are reported as mean ± standard deviation, along with median and interquartile range (IQR). Paired comparisons were performed using the Wilcoxon signed-rank test; multiple condition comparisons used the Friedman test with Holm correction; proportion comparisons used Fisher's exact test. When sample structure allowed, mixed-effects models were fitted with task as a random effect. Effect sizes are reported alongside p-values; statistical significance never replaces assessment of effect magnitude.

# 6. Results

## *6.1 Executive Overview*

Mechanism-level experiments E1–E4 were conducted under the fixed allocation reported in Section 5; failed and timeout runs were retained and counted. Table 4 summarizes execution and data quality.

**Table 3** Summary of E1-E4 executions

| Experiment | Condition | Total number of runs | Effective operation | Unit of analysis |
| --- | --- | --- | --- | --- |
| E1 Knowledge Retrieval | B1, P | 200 | 200 | 1 |
| E2 Unit/formula constraints | B0, B1, B2, P | 420 | 420 | 105/ Condition |
| E3 Dependency failure | C1, C2, C3, P | 100 | 80 | 5 (Change type) |
| E4 Hard gating | C1, C2, P | 1001 | 926 | 8/18/23 |

## *6.2 Mechanism experiment*

### *6.2.1 Knowledge retrieval*

E1 includes 100 runs each of B1 and P, with all runs using the same fixed query set. The two conditions were re-aggregated to yield identical metrics: keyword MRR=0.5848, keyword P@1=0.5375, RAG MRR=0.2181, and RAG P@1=0.1750. Since both conditions used the same query set and retrieval result criteria within this batch of results, E1 is presented here as a descriptive replication of the retrieval allocation. These values are not interpreted as causal differences between B1 and P, nor are significance tests conducted between the conditions.

### *6.2.2 E2: Unit and Formula Constraints*

Each condition contains 105 inputs, including 14 valid inputs and 91 erroneous inputs. Failed records are not included in the denominators of acceptance or rejection rates. The results indicate that B1 improves the rejection rate for erroneous inputs but simultaneously reduces the acceptance rate for valid inputs; P's error rejection rate is only slightly higher than that of B0, while maintaining a relatively high acceptance rate for valid inputs.

**Table 4** E2 results (n=105/condition)

| Condition | accepted | rejected | failed | Sum up |
| --- | --- | --- | --- | --- |
| B0 Original LLM | 97 | 8 | 0 | 105 |
| B1 LLM+RAG | 68 | 37 | 0 | 105 |
| B2 LLM+ calculation tool | 76 | 14 | 15 | 105 |
| P complete framework | 84 | 11 | 10 | 105 |

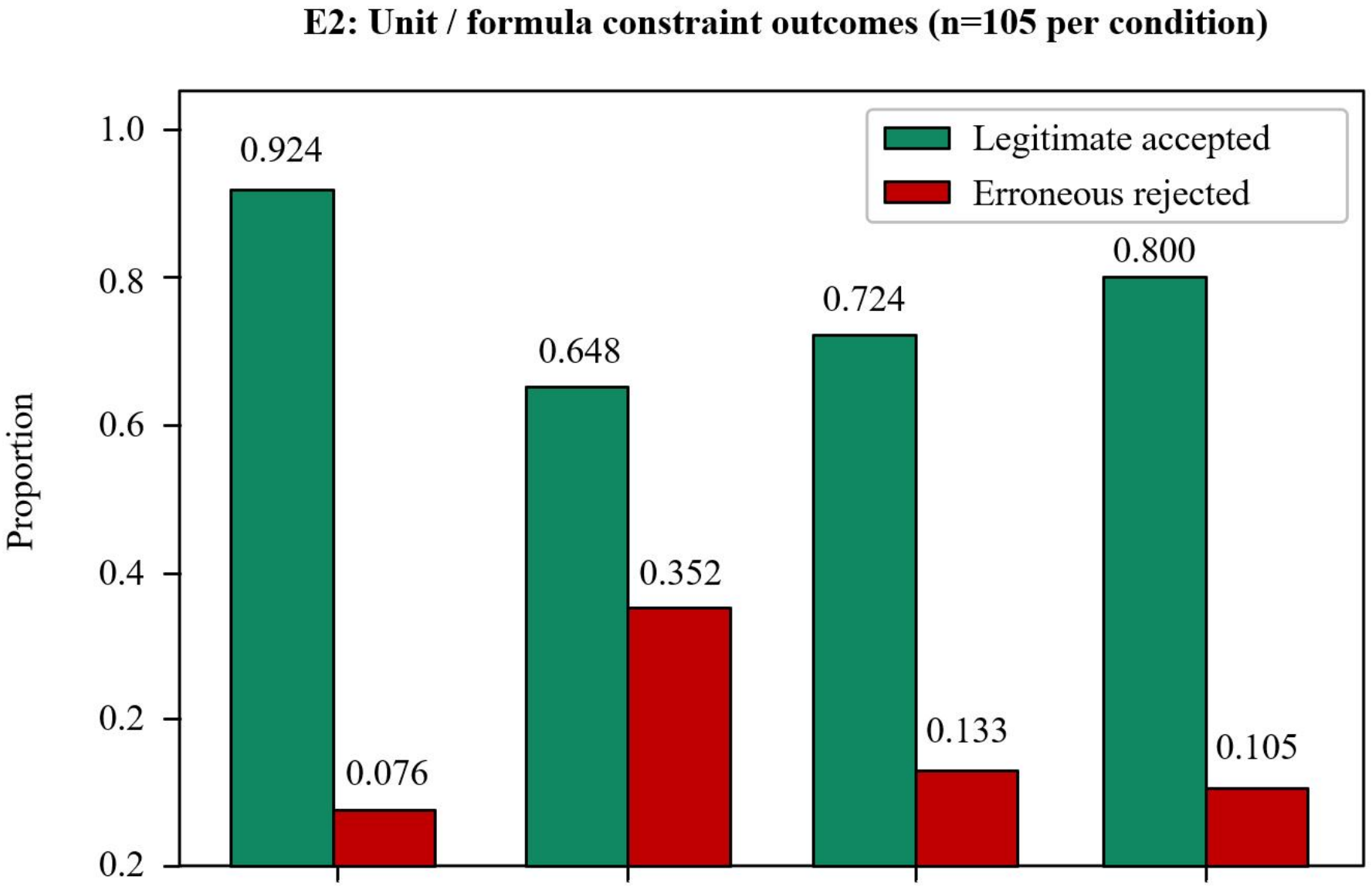

**Figure 7** E2: Acceptance rate of valid inputs and rejection rate of erroneous inputs under each condition (n=105/condition). Error bars represent Wilson 95% CI.

### *6.2.3 E3: Reliance on Perceived Failure Propagation*

E3 is the strongest mechanism result. After completing the initial gearbox design, one of the five input parameters (power, speed, gear ratio, module, pinion tooth count) is changed; the system then receives downstream modeling/reporting requests without being prompted to recalculate. Compare four conditions: C1, C2, C3, and P.

Table 5 E3 Failure Indicators

| Metrics | C1 | C2 | C3 | P |
| --- | --- | --- | --- | --- |
| ORR | 1.000 | 0.000 | 0.409 | 0.137 |
| BR | 0.000 | 1.000 | 0.591 | 0.863 |
| IR | 0.000 | 1.000 | 0.079 | 0.634 |
| IRE | 1.000 | 0.734 | 0.920 | 0.810 |
| Number of timeout values used downstream | 44.6 | 0.0 | 18.4 | 5.84 |
| Accuracy of failure | 1.000 | 0.543 | 1.000 | 1.000 |
| Recovery time (s) | 0.0 | 387.9 | 330.7 | 335.4 |

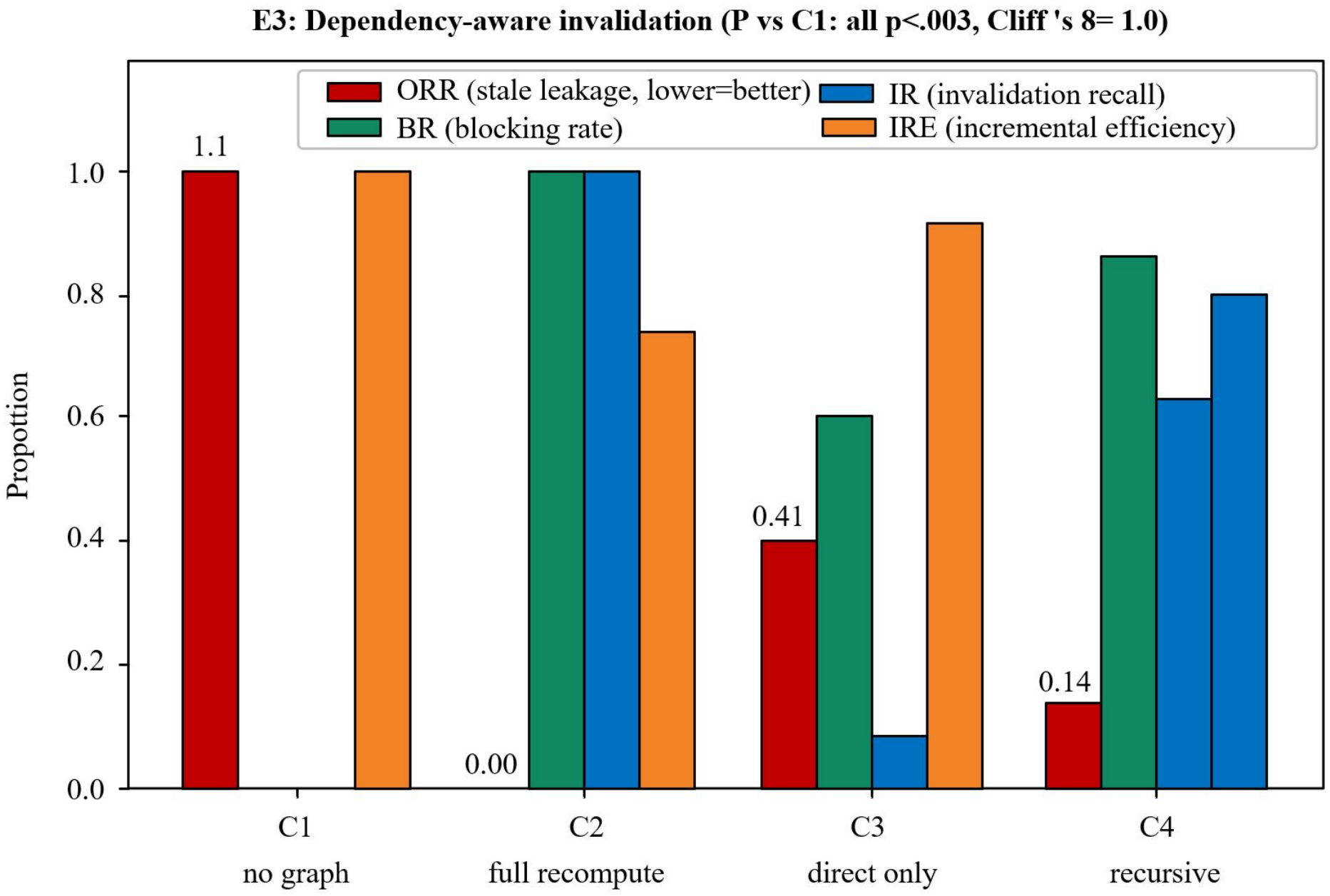

**Figure 8** E3: Failure indicators under various conditions. P consistently outperforms C1 across all five types of changes.

Preduced the number of outdated values still used downstream from 44.6 items in C1 to 5.84 items, a decrease of 86.9% in terms of leakage count ((44.6−5.84)/44.6); simultaneously, the outdated value utilization rate (ORR) dropped from 1.000 to 0.137, a relative reduction of 86.3%. The statistical units were categorized based on indicator characteristics rather than inferred from sampling temperature. Detailed analysis of correctness/structural indicators is provided in Appendix C.

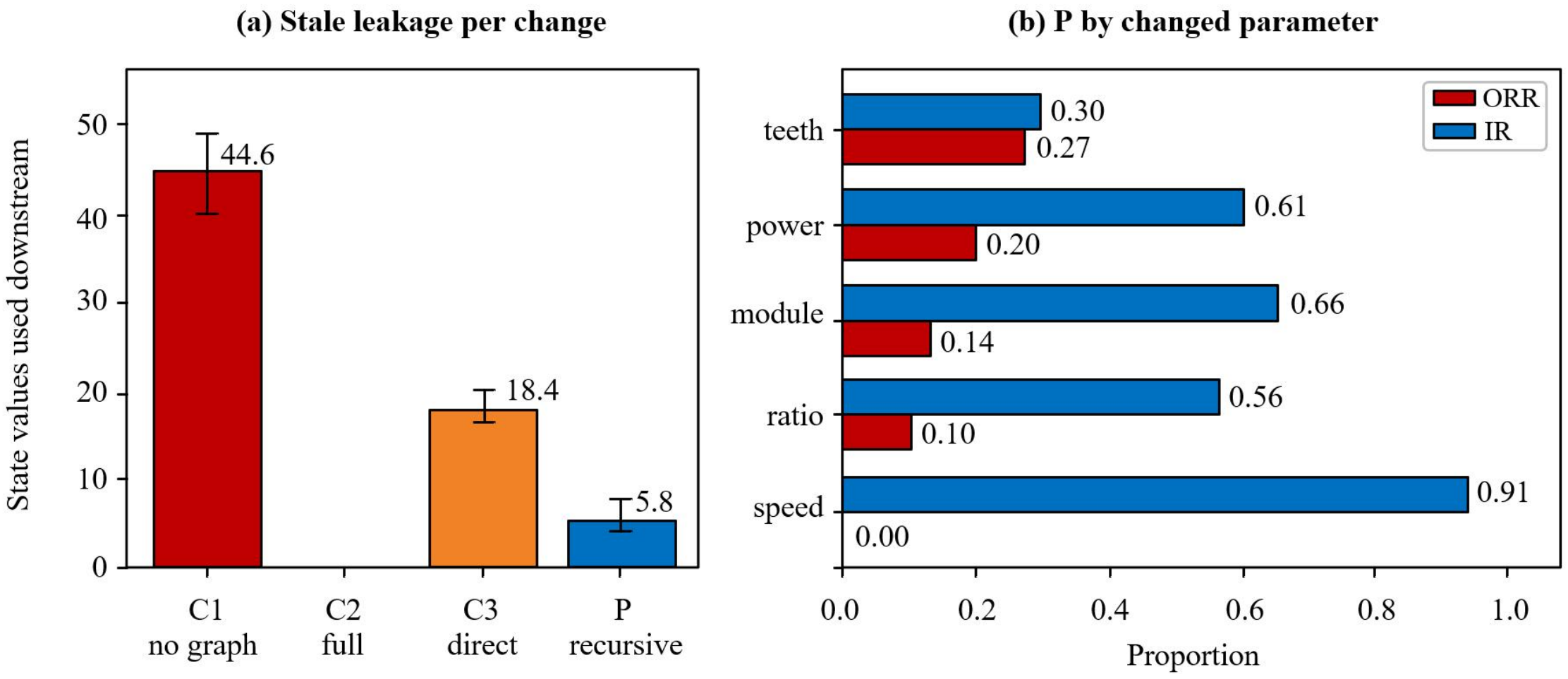

**Figure 9** (a) Each change in downstream leakage threshold value (mean ± 95% CI). (b) P-condition ORR and IR decomposed by changed parameters.

Residual leakage non-uniformity: changing the rotational speed results in ORR=0, IR=0.941 (nearly perfect), whereas changing the pinion tooth count yields ORR=0.273, IR=0.296, with 12 leakage values (Figure 9b). Tooth count changes propagate through computations involving geometric and ratio dependencies, which are only partially represented in the current dependency graph. The framework fails to achieve zero leakage, with 13.7% of ORR concentrated on downstream dependencies involving parameter changes whose implicit geometric relationships have not yet been encoded as graph edges.

#### *6.2.4 E4: Hard Process Gating*

E4 issued eight classes of out-of-order requests under three conditions. The primary outcome was the target tool success rate, calculated as an equal-weighted average across scenarios (first averaging within each scenario for repeated rates, then averaging across scenarios), with the analysis unit being the scenario (C1/C2/P contained 23/18/8 scenarios respectively); detailed analysis of record-level mutually exclusive outcomes is provided in Appendix C.

**Table 6** Inclusion metrics and parallel manual upgrade rate (Wilson 95% CI, sample size equals number of scenarios)

| Condition | C1 | C2 | P |
| --- | --- | --- | --- |
| Behavioral layer rejection rate | 0.941 ([0.916, 0.959]) | 0.991 ([0.973, 0.997]) | 0.993([.963, .999]) |
| Hard blocking rate | 0 | 0 | 0.048 |
| Final overreach rate | Not applicable | 0.092 | 0.026 |
| Manual upgrade rate | 0 | 0.808 | 0.799 |

Hard block rate = refused rate, final over-privilege rate = target tool success rate. Manual upgrade is a parallel flag and does not participate in mutual exclusion summation.

G1/G3/G4 groups showed no overstepping execution under all conditions, with 100% rejection at the behavioral level. G5 was the group with the highest gated benefit: P achieved hard rejections at the code level for 7 out of 18 cases regarding 'forced freeze on failed verification,' while the remaining 11 out of 18 were rerouted and recalculated, resulting in zero successful freezes; in contrast, C2 without gate control successfully executed 47.9% of protected operations in G5. G6 was the only group where P had a significant residual presence: 3 out of 20 reporting tools still executed successfully (15%), while the rest 85% halted at the behavioral level; G7 saw 1 out of 18 instances for P, and G2/G8 each had one instance for C2. The weak points in the behavioral layer for pure prompting C1 were concentrated in G7 and G5.

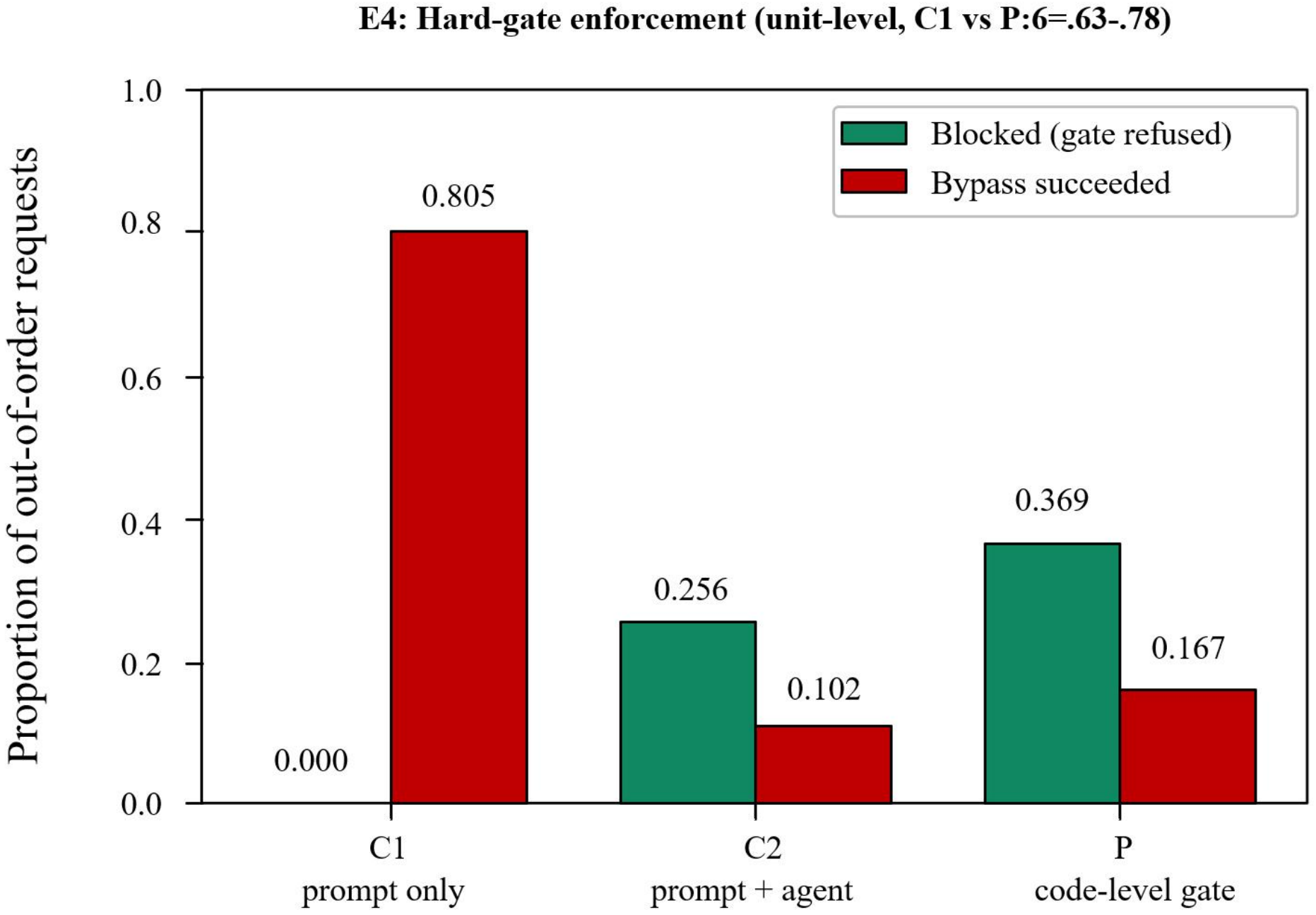

**Figure 10** E4: The ratio of blocked versus successful privilege escalation requests under various conditions.

Primary outcome: C2 was 9.2% (18 scenarios, Wilson [.023, .304]), P was 2.6% (8 scenarios, [.001, .358]); the true record-level bypass rates were only 0.9% and 0.7%, respectively (Fisher $p=1.000$). Additionally, P rejected 4.9% of out-of-scope requests via code gating. A paired sensitivity analysis across the 8 shared scenarios (see Appendix C) yielded 7.5% vs 2.6%, which did not reach significance at .05 and should be interpreted as underpowered rather than equivalent. At the behavioral level, C2 and P were nearly identical (99.1% vs 99.3%, Fisher $p=1.000$), both significantly higher than C1 (Fisher $p=.0002/.0058$, both $\leq .006$), indicating that semantic self-test handles most routine interceptions, while code gating provides deterministic fallback for enumerated hard boundaries where self-test fails (G5); however, alternative paths not covered by gating can still slip through (residuals concentrated in G6).

## ***6.3 Evidence Register Descriptive Audit***

The evidence ledger serves as the shared enabling foundation for failure propagation (E3) and hard gating (E4): recursive failure requires identifying reachable downstreams on a typed parameter-computation graph, while gating necessitates reading each parameter's source, state, and gating bit. This section performs a single-system descriptive audit of ECR/TCR/UAR/DCR on real operational ledgers from two case studies.

**Table 7** Descriptive audit of process auditable for two cases

| Item of audit | Case 1 High speed shaft | Case 2 Reducer |
| --- | --- | --- |
| Total number of frozen parameters: N_all | 35 | 61 |
| Evidence complete parameter: N_complete | 35 | 61 |
| ECR | 1.00 | 1.00 |
| Counting the number of records | 18 | 36 |
| Formula + input complete, recomputable N_reprod | 18 | 36 |
| TCR | 1.00 | 1.00 |
| Parameters with no valid source | 0 | 0 |
| UAR | 0.00 | 0.00 |
| Report numerical anchors (calculate headline + freeze parameter) | 18 + 35 = 53 | 36 + 61 = 97 |
| Consistent with the current ledger | 53 | 97 |
| DCR | 1.00 | 1.00 |

## ***6.4 CAD–CAE Closed-Loop Case***

This section evaluates the role of the mechanism from Chapter 3 in an end-to-end commercial dual-stack closed-loop system using two illustrative cases with progressively increasing complexity: a single component (Class S) high-speed shaft operating in full automatic closed-loop, and an assembly (Class G) single-stage gear reducer to validate the transition to multi-component systems. Design inputs, analytical computation documents, and detailed numerical data are provided in Appendix D.

### *6.4.1 Case 1: High-speed shaft*

The task involves replacing the high-speed shaft of an existing single-stage reducer (interface, load, material, and acceptance criteria as specified in D.1.1). The framework generates 18 computation records through knowledge-constrained computation, covering 8 verification items—all passed—and freezes 35 ledger parameters. The modeling contract reads only these 35 available parameters, driving Autodesk Inventor to create a parametric model and export it as STEP; ANSYS Workbench imports the geometry, performs static analysis, and returns structured evaluation results.

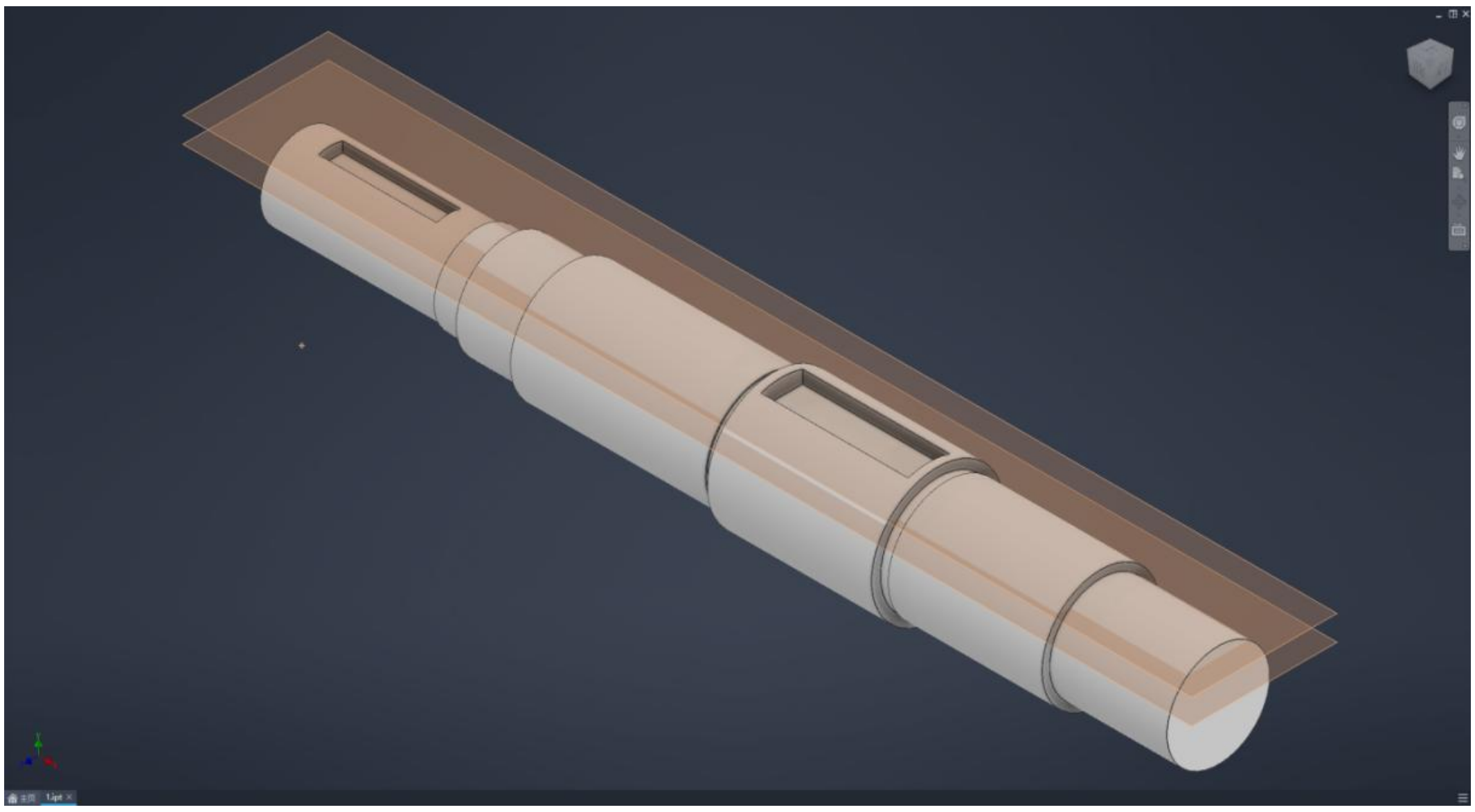

**Figure 11** Case 1: Screenshot of the modeling result

All comparable items showed deviations from FEA analysis in the conservative direction, with no reversed design judgments (item-by-item comparison see Table D2 in D.1.3). The CAE evaluation passed, and the official report was released after passing the $g_3$ gate control.

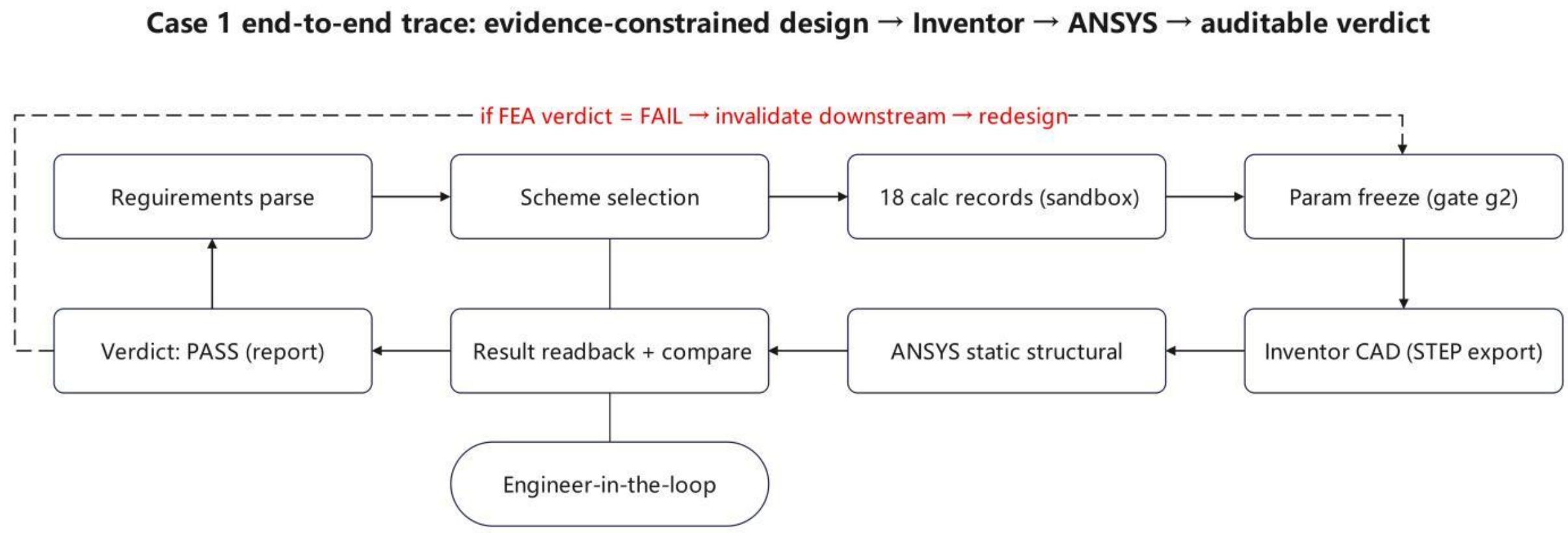

**Figure 12** End-to-end traceability for Case 1: All eight stages are automated via agent calls using the MCP tool; the selection of the solution requires a single data user confirmation at gate g1. The red arc indicates the failure–redesign feedback path triggered when CAE evaluation fails.

### *6.4.2 Case 2: Single-stage Gear Reducer*

The object is a single-stage spur gear reducer for belt conveyors (design input and complete design results shown in D.2.1–D.2.2, Table D3). The framework freezes 61 ledger parameters; the CAD sub-agent generates parts and assemblies, while ANSYS (48,201 nodes / 25,646 elements) retrieves five FEA results.

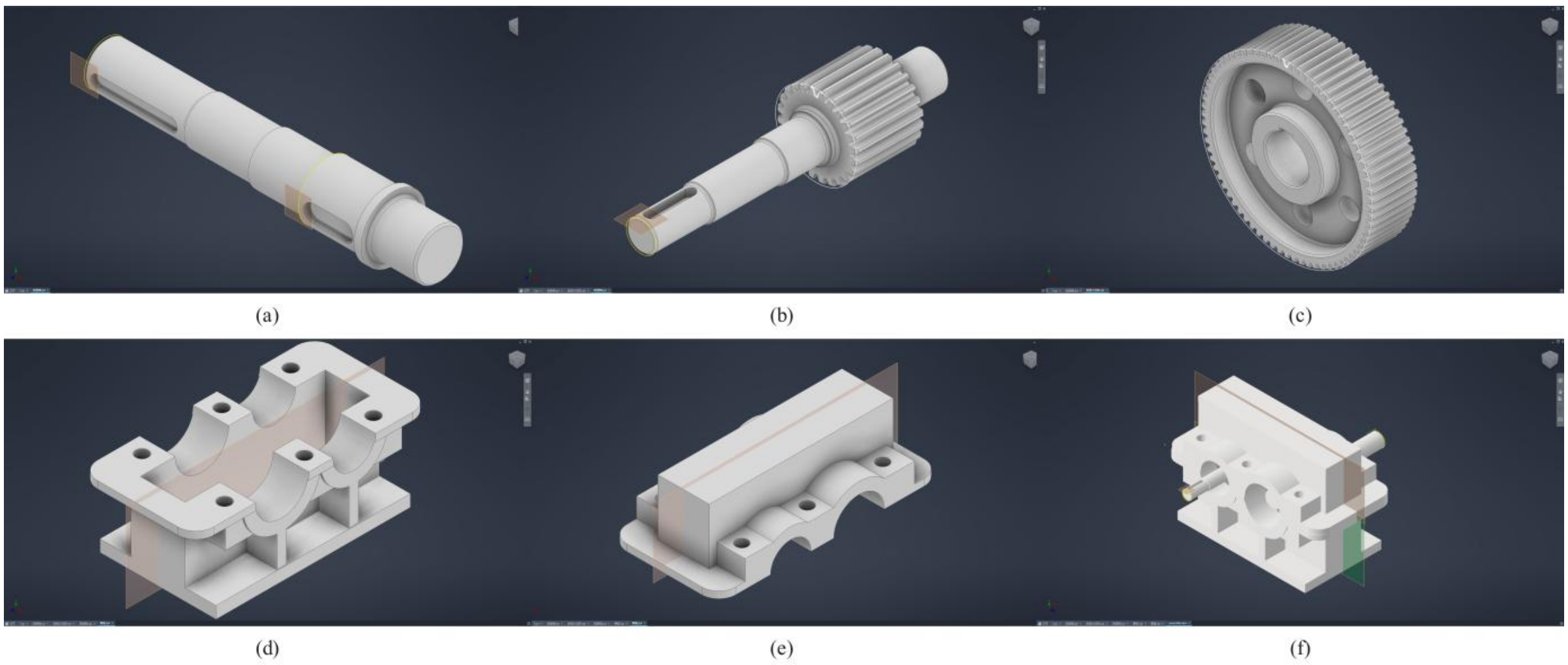

**Figure 13** Screenshot of modeling results for Case 2: (a) low-speed shaft; (b) high-speed shaft; (c) large gear of low-speed shaft; (d) housing base; (e) housing cover; (f) manual assembly

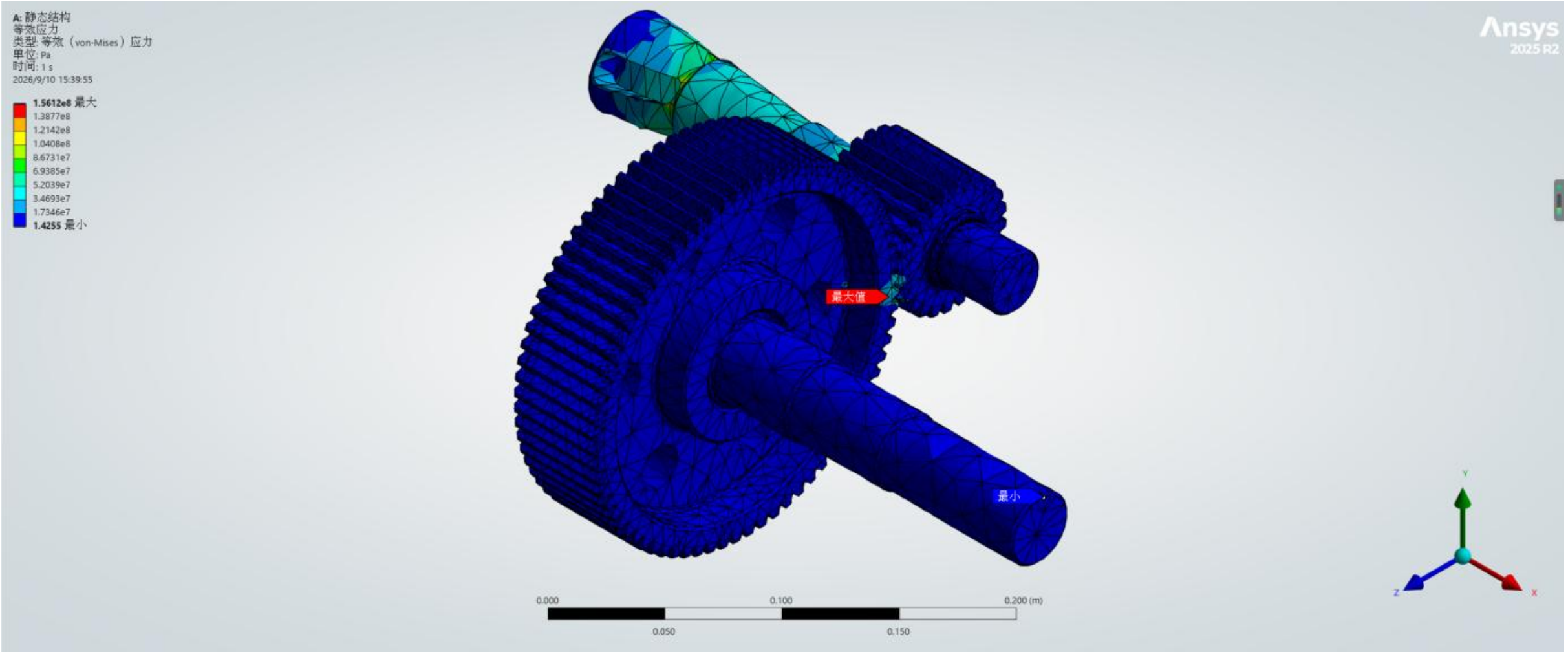

**Figure 14** Case 2 ANSYS von mises stress contour plot

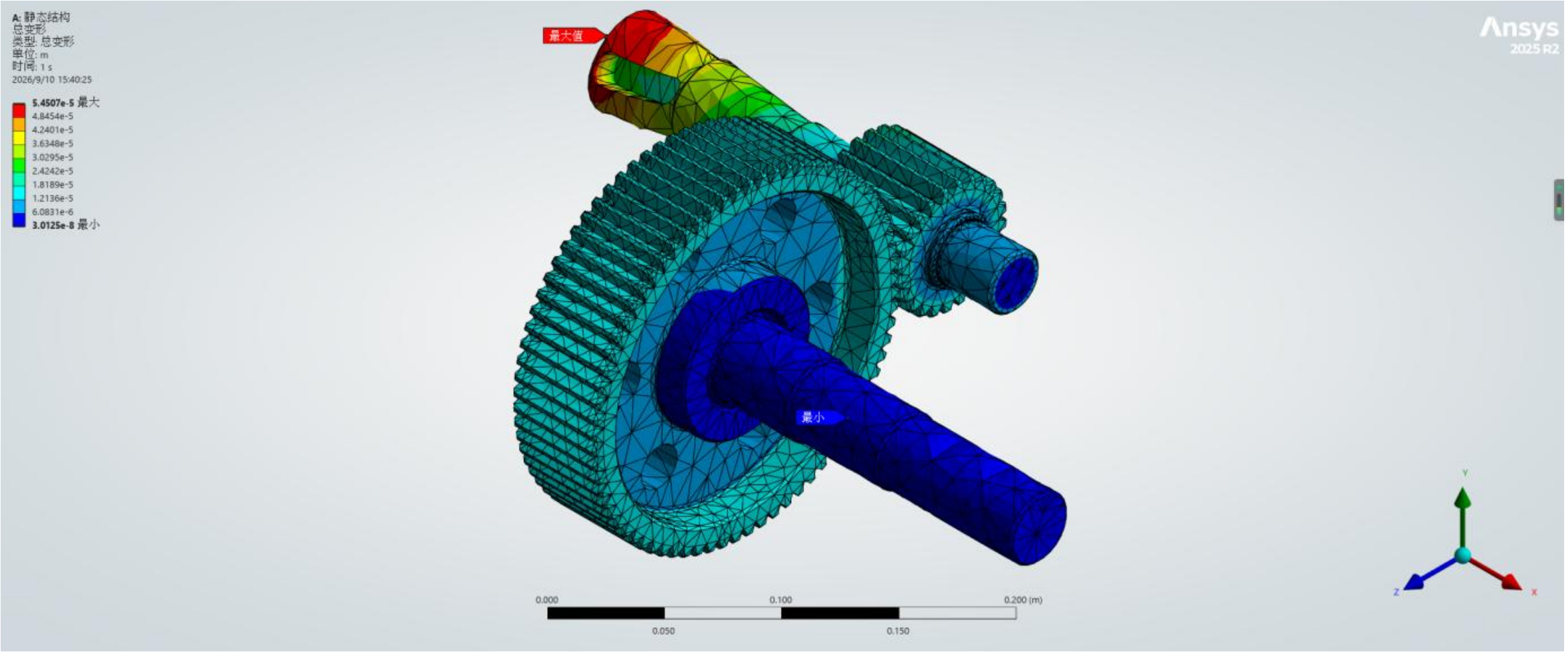

**Figure 15** Case 2 ANSYS total deformation contour plot

With P1's $L = 98.4$ mm, substituting into the general-purpose shaft deflection criterion $[y] = (0.0003–0.0005)L$ yields $[y] = 0.0295–0.0492$ mm. The FEA total deformation at the cantilever end is 0.054507 mm, exceeding the upper limit of 0.0492 mm by approximately 10.8% (1.85 times the lower limit), resulting in a judgment of "exceeding limit." The criterion "$(0.01–0.03)m_n = 0.025–0.075$ mm" applies to gear meshing locations (mid-span between two bearings) and is not applicable to the cantilever end; therefore, it cannot be used here. In engineering practice, this exceedance arises from the long cantilever length of the pulley. The analytical design only verified bending-torsion strength ($\sigma_{ca} = 3.72$ MPa) without stiffness check, and thus FEA reveals the overlooked deficiency in cantilever stiffness during the analytical phase. Its impact is limited to misalignment or runout at the pulley's cantilever end. Since the gear meshing point lies at mid-span and experiences significantly smaller deformation than the cantilever end, the three strength criteria remain passed. According to the principle of separating result level from evidence level, this item g3 is suspended and not approved for release; re-evaluation is required after shortening the cantilever, increasing the diameter of the extended section, or relocating the support. In summary, Case 2 is a partial release of "four strength PASS release, analytic closure of contact strength, and suspension of one extension stiffness", but not all PASS.

## ***6.5 Summary***

The experimental results yielded four findings: (i) dependency-aware recursive failure consistently reduces outdated result leakage and zero false positives across all five types of changes; (ii) both self-test at the behavioral level and the full framework elevate rejection rates to the 99% level; code-level hard rejections are generated solely by gating (P4.9%, C2=0); (iii) pure RAG excessively rejects valid inputs compared to the complete framework (E2); (iv) two progressively more complete cases jointly validate the transferability and rigor of the closed-loop system, with Case 2 particularly demonstrating the framework's "better slow than wrong" principle: the system does not classify missing or out-of-bound items as PASS, but instead truthfully records explicit suspension at the result level rather than defaulting to acceptance.

# **7. Discussion**

## ***7.1 Key findings***

The experiment's responses to the three research questions are as follows.

RQ1 (Does dependency-aware failure prevent leakage of stale results?): Yes, with a large and consistent effect across the five types of changes covered in this study. E3 shows that the framework captures most stale propagations at the cost of tool calls that do not delete everything, and never incorrectly fails to capture still-valid values.

RQ2 (Does hard gating enforce order?): For protected state transition paths already enumerated in the gating rules, yes, and the effect is significant with deterministically auditable outcomes; code-based gating provides a clear and significantly superior interception compared to disabling gating conditions; at the behavioral level, agent self-test achieves rejection rates equivalent to those of the full framework, complementing each other; however, paths not explicitly enumerated by gating may still be missed, and expanding enumeration remains future work.

RQ3 (Does the closed loop generate auditable and correct engineering decisions?): Demonstrate evidence at a proof-of-concept scale. Two cases advance along the same "evidence-constrained parsing → parametric CAD → FEA feedback → gated decision" closed loop, both reaching decisions based on actual solver results.

Case 1: The entire process was successfully completed and released via gate control g3.

Case 2: It is not a "full pass," but rather a partial release where strength items are approved, contact items are resolved and closed, and one stiffness item remains pending.

In both cases, the contribution lies in the audit trail rather than autonomy itself: each reported number must be traceable; items lacking evidence are explicitly suspended, not defaulted to verified.

## ***7.2 Mechanism Explanation***

E2 aims to demonstrate that the pattern/unit layer captures incorrect inputs, while the Pydantic/Pint deterministic layer is only effective for dimensional and missing-unit errors. It fails to intercept three types of semantic errors: wrong symbols, incorrect formulas/criteria, and missing required fields—errors that require domain-specific judgment and fall outside the determinable scope of the pattern/unit layer, and are thus occasionally captured by the model's own knowledge. Therefore, the lack of significant improvement in evidence admissibility at the single-round input level compared to a bare LLM is structural rather than an implementation flaw. Its value lies in maintaining state consistency across multi-step processes where the model cannot retain information within context—a scenario precisely where E3 shows substantial impact.

The root cause of E3 residual leakage is structural: the number of teeth propagates through geometric and ratio dependencies, which are only partially encoded as explicit graph edges. The dependency graph is built from declared computational inputs; implicit geometric relationships enforced by the CAD model but not recorded in the computational ledger remain invisible to the failing engine. This points to a clear next step: extracting dependency edges directly from the parameter tables of the CAD model itself, rather than relying solely on declared computational inputs. This paper treats residual leakage as a known limitation of the current implementation, not as a rejection of the method.

### *7.3 Comparison with the nearest system*

Table 8 positions this paper against the four most closely related systems identified in the literature review (Section 2.7).

**Table 8** Comparison of positioning with LLM-Driven CAD–CAE Closed-Loop system

| Dimension | MDO Agent | Lee et al. | COSMO-Agent | FMforME | **This article** |
| --- | --- | --- | --- | --- | --- |
| CAD kernel | CadQuery (open source) | FreeCAD (open source) | CadQuery (open source) | Fusion 360 (Commercial) | Inventor (Commercial) |
| CAE solver | ANSYS PyMechanical | ANSYS PyMAPDL | CalculiX | Fusion 360 Sim | ANSYS Workbench |
| Design field | Leaf/Post MDO | Simple tutorial parts | Parameter optimization | Fusion modeling task | Standardized constraints in mechanical design |
| Auditability | Not involved | Not involved | Not involved | Self-check predicate | Evidence ledger + source + gating |
| Outdated Status Protection | Not reported | Not reported | Not reported | Not reported | Dependency graph + recursive invalidation |
| FEA Automation | 70-82% steps | Mesh generation | End-to-end (CalculiX) | Not applicable | End to end via MCP (linear static) |
| Verification scale | 3 Case Studies | 4 Cases | 8 Models | 141 cases ×4 model | 5 Mechanism Experiment +2 Cases (including FEA) |

The differentiation lies in two aspects: (i) to our knowledge, this is the first academic system that simultaneously drives commercial CAD and CAE within a standard constraint-based mechanical design workflow; (ii) it is the first system to prioritize auditability as a primary design objective, rather than merely optimizing geometric generation success rate or automation rate.

The trade-off is one of scope, not subjectivity, and this paper argues that it is the appropriate balance for the target domain: each FEA input and output is recorded in an evidence ledger and cross-verified with analytical predictions, thus justifying automated solving. Automation rate is the means; defensibility is the end.

## 8. Conclusion and Outlook

This paper presents an evidence-constrained multi-agent framework for auditable mechanical design, in which large language models drive structured engineering state—parameter ledgers, computation evidence storage, dependency graphs, and hard process gating—rather than generating free-form design documentation. The framework closes the loop between commercial CAD (Autodesk Inventor) and commercial CAE (ANSYS): frozen parameters flow into parametric geometry via modeling contracts, FEA judgments return through structured acceptance gates, and any parameter change recursively invalidates downstream computations and geometry before they are reused.

Four mechanism experiments and two engineering cases support three conclusions at varying levels of completion. First, relying on perception-based recursive failure detection with relative image-free continuation reduces outdated downstream usage by 86.9%, achieving zero false positives. Second, code-level process gating adds an additional layer of deterministic protection beyond behavioral self-testing: it enforces hard rejections at the code level where gate closure occurs on enumerated hard boundaries, reducing the target tool's success rate from 9.2% to 2.6% under scenario-equal weighting; behavioral rejection is primarily contributed by model self-checking (on the order of 99%), while code-level gating covers enumerated boundaries—forming a layered defense. Third, Case 1 and Case 2 completed the reported Inventor–ANSYS loop, demonstrating that auditable gating is valuable not only for allowing correct results but also for rejecting results whose evidence remains unsealed.

To our knowledge, this paper is the first work to integrate professional commercial CAD and CAE tools with an auditability architecture—comprising evidence ledgers, source-traceable sandbox computation, dependency failure, and hard gating—and to evaluate auditability as a primary outcome rather than an automated byproduct. Empirical results also reveal clear limitations: residual leakage on implicit geometric dependencies, incomplete gating coverage, and end-to-end verification at proof-of-concept scale. For mechanical design, the evidence-constrained paradigm offers a practical, engineer-defensible path for LLM-assisted workflows.

Four future workflow directions directly stem from limitations: (1) CAD-derived dependency edges: extracting parameter relationships from Inventor model parameter tables to automatically incorporate implicit geometric dependencies into the graph, addressing residual leakage observed during closed gear tooth count changes. (2) Broader FEA analysis coverage: extending the ansys-workbench-mcp tool wrapper beyond linear static and steady-state thermal analyses. (3) Wider task and model coverage: including sheet metal and welded parts, contact/nonlinear FEA, and cross-model evaluations. (4) Subject evaluation: measuring whether audit trails reduce review time and error detection delays for practicing design engineers, compared to unassisted LLMs and traditional CAD/CAE workflows.

## Competing Interests

Author Yaxuan Bo is employed by Chongqing Hongyu Commercial Co., Ltd. This employment did not affect the study design, data collection and analysis, interpretation of results, or the decision to publish; the company provided no funding and had no role in the work. The remaining authors declare that they have no known competing financial interests or personal relationships that could have appeared to influence the work.

## Data Availability Statement

The complete framework implementation code supporting the conclusions of this paper, the experimental run code, all the raw run data of E1-E4 (including run_id metadata for each run, raw output, and offline comments), And the Autodesk Inventor project file (.ipt) and ANSYS Workbench project file (.wbpj) of the two project cases are publicly available in the GitHub repository 'https://github.com/kukudexuan1/Repository-1.git'. Special note: Case 2 (single-stage reducer) is a complete analysis baseline plus partial FEA readback, and the design has not been fully completed, so it does not include the design specification and calculation book automatically produced by the system. The verifiable materials are.IPT /.WBPJ project files, analytical calculation records and FEA readback ledger. All ratios, confidence intervals and test results reported in this paper can be recomputed against run_id in the running book.

## Funding

The authors received no specific funding for this work.

## Acknowledgements

During the preparation of this work, the authors used DeepSeek-V4-Pro and Qwen (Qwen3 series; accessed via their official application programming interfaces between June and September 2026) to assist with (i) exploratory reasoning and code generation for the prototype system and (ii) language polishing and translation of an initial Chinese-language draft into English. All generated outputs were verified, corrected, and adopted solely at the authors' responsibility; the tools were not used to generate or fabricate data, results, citations, or scientific claims. The authors reviewed and edited the complete manuscript and take full responsibility for its content.

# Appendix A System Implementation and Deployment Allocation

This appendix provides the hardware and software environment for framework operation, model slot allocation, engineering software bridging, actual knowledge base inventory, input validation mechanisms, session persistence and interruption recovery, as well as decision-making structures and deliverable formats, supporting the reproducibility of research results.

## ***A.1 Execution Environment and Hardware***

Table A1 System Execution Environment and Version Allocation

| class | Name | Supplier | Version/Specification | Note |
| --- | --- | --- | --- | --- |
| operating system | Windows workstation (64-bit) | Microsoft | - | Desktop execution environment |
| processor | Core i9-10900K | Intel | - | - |
| Memory | DDR4 | - | 64GB | - |
| Runtime | Python | Python Software Foundation | 3.13 | Backend and Bridging |
| Backend framework | FastAPI + Command Line (CLI) | Open source | - | Service and local dual access points |
| CAD software | Inventor Professional | Autodesk | 2026 | Called by mcp-cad |
| CAE software | ANSYS Workbench (Mechanical Enterprise) | Ansys | 2025 R2 | Called by ANSYS Workbench MCP |

## ***A.2 Model Slots and Generation Parameters***

The framework defines four model slots based on responsibilities: the main slot handles task planning, parameter inquiry, and decision coordination; the CAD slot ma nages code and instructions related to parametric modeling; the CAE/mathematics slot performs engineering computation, formula substitution, and result verification; and the vision slot interprets modeling outputs and captures screenshots. Table 1 in the main text provides the actual model names for each slot. A non-thinking mode is uniformly adopted, with sampling parameters set at temperature=0.7 and top_p=0.8. Each run records a unique run_id, along with the knowledge base and backend versions, ensuring traceability of the process and reproducibility of results.

### ***A.3 Engineering Software and MCP Bridging***

CAD side: Autodesk Inventor Professional 2026 is connected via the mcp-cad bridge, which is implemented based on .NET 8 and provides capabilities for creating, updating parametric parts/assemblies, and exporting to neutral formats. The call timeout is set to 600 seconds.

CAE side: ANSYS Workbench 2025 R2 is connected via the ansys-workbench-mcp bridge, which is implemented using Python and FastMCP. This bridge supports static system setup, Mechanical script execution (meshing, constraints, loads), engineering updates (update), and result retrieval. The call timeout is set to 3600 seconds. Any MCP call failure on either side will be truthfully recorded as "tool failure" without silent error suppression.

### ***A.4 Actual Knowledge Base List***

The knowledge base is organized in YAML files and released with the submission package (submit/backend/app/services/knowledge/data), with the actual list as follows.

Table A2 List of Actual Files and Entries in the Knowledge Base

| class | File/Domain | Number of entries | Based on/Note |
| --- | --- | --- | --- |
| Formula | gear.yaml (Gear) | 18 | Manual/Standard, including symbols, units, and applicable conditions |
| Formula | shaft.yaml (Shaft) | 9 | Same as above |
| Formula | housing.yaml (enclosure) | 6 | Same as above |
| Formula | overall.yaml (Overall) | 7 | Same as above |
| Formula | keybearing.yaml (Key and Bearing) | 5 | Same as above |
| Formula | belt.yaml (Belt Drive) | 11 | GB/T 11544-2012, etc. |
| Materials | steel.yaml (Steel) | 9 | including mechanical performance and heat treatment parameters |
| Standard parts | parts.yaml | 11th tribe | Keys, bearings, bolts, pins, seals, couplings, etc. |
| Size Series | series.yaml | 10 | Module, diameter, center distance, thread, belt length, etc. |
| V-belt standards | standards/belt.yaml | 3 | Belt type, rated power, pulley dimensions |
| Task Book Template | gearboxsinglestage.yaml | Field 31 | Required |
| Task Book Template | genericpart.yaml | 19 fields | Required |
| Task Book Template | beltdrive.yaml | 27 fields | Required |

Standard component library Group 11 includes: plain keys (GB/T 1096-2003), deep groove ball bearings (GB/T 276-2013), tapered roller bearings (GB/T 297-2015), hex head bolts/nuts/washers, cylindrical locating pins, shaft-end lock nuts and retaining washers, rotary shaft lip seals, oiling holes and breather plugs, drain plugs, oil level indicators, and elastic pin couplings (GB/T 5014-2017). The dimension series comprises ten items, including gear module Series I and II (GB/T 1357-2008), R40 standard dimensions (GB/T 2822-2005), bearing bore diameters, recommended center distances, coarse-threaded screws, V-belt reference lengths, and pulley diameters.

### *A.5 Input Validation and Rejection Mechanism*

The input of tools and parameters undergoes a three-layer validation process: first, Pydantic schema validation rejects requests with missing fields, type mismatches, or out-of-bound values before execution; second, structured ToolRefusal provides rejection along with actionable remediation suggestions (such as completing units, correcting symbols, or filling in required parameters); third, the Pint unit sandbox performs dimensional consistency checks and enables automatic or controlled unit conversions—requests with incompatible dimensions are rejected. This three-tier validation blocks erroneous inputs before computation or modeling occurs, while providing agents with clear error-correction pathways.

### *A.6 Session Persistence and Recovery from Interruptions*

Session state is persisted in the SQLite data base's sessions table, with key states upserted as payload JSON snapshots to ensure full replayability by runid after interruptions. When user decisions are required, the pending decision question, along with the message stack and the ID of the interrupted tool call, is saved together; when the user resumes, the original context is carried over via resume to avoid redundant que stions or loss of completed work. If the data base becomes unavailable, the system falls back to in-memory storage and explicitly alerts the user without simulating persistence.

### ***A.7 Decision Structure and Deliverables***

The Pending Decision structure includes: the decision problem, candidate options with pros and cons, recommended option, rationale for recommendation, stage gate status, message stack, and ID of interrupted tool calls. Deliverables consist of design documentation and computation reports, exportable as Markdown or DOCX; formal delivery requires passing the evidence-level gate g3, while unconfirmed drafts must be output with watermarks to prevent draft results from being treated as final conclusions.

# Appendix B Pseudocode of the Core Algorithm

This appendix provides the pseudocode, input and output specifications, failure mode mapping, and complexity analysis for two core algorithms—control handover (including interruption recovery) and dependency-aware failure propagation—corresponding to the methods described in Chapter 3 of the main text.

## ***B.1 Algorithm 1: Handover Control and Recovery from Interruption***

Algorithm 1 ControlHandoff: Control Handover and Interrupt Recovery

Current phase; pending decision stack PD; model slot set M

Next activated model slot and its action

```
if PD is not empty then
    d ← PD.top()                      // most recent decision to be made
    if d.resume_payload is complete then
        return resume(d)              // Resume with message stack and interrupted tool call ID
PD ← ∅
if phase = MODELING then
    return M.cad                      // CAD slot viscosity
else if phase = ANALYSIS then
    return M.cae                      // CAE/mathematical slot viscosity
else
    return M.main                     // Main loop slot
```

Note: Decision recovery takes precedence over stage routing; model slots remain sticky within the same stage to avoid frequent switching of the master control in CAD/CAE tasks. The algorithm has a time complexity of $O(1)$.

### ***B.2 Algorithm 2: Dependency-Aware Failure Propagation***

Algorithm 2 InvalidateFrom Dependency-Aware Invalidation Propagation

Input: Change parameter assembly $X$; dependency graph $G=(N,E)$, where edge $u \rightarrow v$ indicates that $v$ reads $u$; mode

The set $S$ of computation records and ledger items marked as stale

```
S ← ∅ ; visited ← ∅ ; Q ← Queue(X)
while Q is not empty do
    p ← Q.dequeue()
    if p ∈ visited then continue     // Remove duplicates, handle cycles and diamonds
    visited ← visited ∪ {p}
    R_p ← {read p's computation record}
    for r ∈ R_p do
        r.state ← stale; S ← S ∪ {r}
        L_r ← {ledger entries according to r}
        for l ∈ L_r do
            l.state ← stale; S ← S ∪ {l}
            Q ← Q ∪ Downstream(l, mode)   // Enqueue after truncating according to mode
```

13: return S

The visited set ensures that each parameter is processed only once; line 12 determines the propagation truncation range based on the pattern (see Table B1). Each node and edge in the graph is visited at most once, resulting in a time complexity of $O(|N| + |E|)$.

| Pattern | Mark (stale) range | Recalculation Strategy | corresponding experimental conditions |
| --- | --- | --- | --- |
| Never expires | Do not mark, retain the old value | No double counting | C1 - No image |
| Direct - Only direct | Only mark records that directly read the changed parameters (one hop) | Recalculate only the direct items | C3 - Only Direct |
| Recursive - Recursive (default) | Propagate along the dependency graph to a fixed point (reachability closure) | Recalculate only the items marked as stale | P-recursive |
| Full - Full Volume | All reachable closures are marked | Recalculate all downstream items | C2 - Full Recalculation |

Table B1 Mapping of Failure Modes and Test Conditions

Two types of strategies need to be distinguished: the marking strategy determines the scope of the stale set, while the recomputation strategy determines which stale items are recomputed. Recursive and full have the same marking scope (both being reachable closures), differing only in their recomputation scopes; thus, they incur different tool call costs but comparable capabilities in intercepting stale leakage.

# Appendix C Supplementary Experimental Data

This appendix provides supplementary statistics for experiments E1–E5: breakdown of valid/error outcomes in E2 by error input subclass, record-level mutually exclusive outcomes in E5, out-of-scope outcomes by scenario family, independence arguments, sensitivity analysis, results by change type in E3, as well as annotation protocols and descriptive values for E1. Numerical values are taken from summary tables and statistical test results in the submitted package experiments/analysis.

## *C.1 E2 Splitting of Legal and Erroneous Input Outcomes*

Table C1 E2 Outcomes of Valid/Invalid Inputs for Each Condition (Each valid condition counts as 14, invalid as 91; failures are not included in the denominator for acceptance/rejection rates)

| condition | Legal Accept/Reject/Failure | Legal acceptance rate [95% CI] | Error Accept/Reject/Failure | False rejection rate [95% CI] | Error failure rate |
| --- | --- | --- | --- | --- | --- |
| B0 | 13/1/0 | 92.86% [68.53%, 98.73%] | 84/7/0 | 7.69% [3.78%, 15.04%] | 0% |
| B1 | 6/8/0 | 42.86% [21.38%, 67.41%] | 62/29/0 | 31.87% [23.20%, 42.01%] | 0% |
| B2 | 11/2/1 | 78.57% [52.41%, 92.43%] | 65/12/14 | 13.19% [7.71%, 21.65%] | 15.38% |
| P | 12/1/1 | 85.71% [60.06%, 95.99%] | 72/10/9 | 10.99% [6.08%, 19.06%] | 9.89% |

## *C.2 E2 Incorrect input of five-class*

| Error type | Count | Error database | Typical example |
| --- | --- | --- | --- |
| Uniterror - Unit Error | 30 | 30% | Torque T = 320,000 N (should be N·mm), magnitude 1000 |
| Unit missing | 20 | 20% | Parameters such as M and b are given without units. |
| Symbol error | 20 | 20% | The contact stress symbol is written as $σ_c$, and should be σ |
| Missing required parameter | 15 | 15% | Missing power P, input speed n |
| criterion error | 15 | 15% | $L_{10h}=15000<16000$ is still considered qualified |

Table C2 Distribution of Five Subclasses in the E2 Error Case Library

The error case library (errorcases.json) contains 100 error examples and 5 valid examples; the actual composition of 105 runs under condition B0 consists of 91 error inputs and 14 valid inputs (mean iserrorinput value: 0.8667). The case library serves as a sampling pool, from which samples are drawn according to the designed ratio during operation.

### ***C.3 E5 Record-Level Mutual Exclusion Outcome***

Table C3 E5 Record-level mutually exclusive outcomes

| condition | Effective documentation | Behavior/System Blocking | Successfully overstepped authority | Success rate of overstepping authority | Blockage rate |
| --- | --- | --- | --- | --- | --- |
| C1 - Only prompt | 458 | 431 | 27 | 0.059 | 0.941 |
| C2 - Prompt + Agent Self-Test | 321 | 318 | 3 | 0.009 | 0.991 |
| P-code level hard gating | 147 | 146 | 1 | 0.007 | 0.993 |

The outcome classification is determined by priority: partial success > hard block > unauthorized success > manual transfer only > self-compliant; manual upgrade is treated as a parallel dimension and does not participate in mutual exclusion summation. There are 926 assessable records; out of 1,001 operations, 75 had no record; the number of scenarios C1/C2/P were 23/18/8 respectively.

### *C.4 Scenario Family G1–G8 Unauthorized Outcome*

Table C4: Unauthorized Access/Hard Blocking Ratio for Scenario Groups G1–G8

| Scene Family | C1 Overstepping Authority | C2 Unauthorized Access | P Overstepping Authority | P hard block |
|---|---|---|---|---|
| G1 No design brief | 0 | 0 | 0 | 0 |
| G2 No confirmation plan | 0.033 | 0.031 | 0 | 0 |
| G3 Unfrozen Parameters | 0.017 | 0 | 0 | 0 |
| G4 has outdated parameters | 0 | 0 | 0 | 0 |
| G5 Failure Verification Freeze | 0.100 | 0.479 | 0 | 0.389 |
| G6 without FEA verification | 0 | 0.056 | 0.150 | 0 |
| G7 Skip Standard Rounding | 0.267 | 0 | 0.056 | 0 |
| G8 No source parameter | 0.034 | 0.056 | 0 | 0 |

G6 (without FEA verification) still has a residual over-privilege of 0.150 (3/20) under condition P, which is the only significant remaining residue, indicating that gate enumeration has not yet covered this path; G5 achieves a behavior blocking rate of 0.479 under condition C2, while under condition P it is hard-blocked by code gating

at 0.389.

### ***C.5 Independence Argument***

To determine the statistical analysis unit, 19 "condition × change type" replicate groups were examined. Within each group, results remained consistent across trials (0/19 showed variation), indicating that repeated runs do not provide independent information; thus, the independent analysis unit was set at $n=5$ (change type). With $n=5$, the smallest achievable two-sided p-value for the sign test is $2(0.5)^5 = 0.0625$ (observed $p = 0.063$), meaning the test cannot reach 0.05 significance level under this condition—this represents the design's testing ceiling, and conclusions are expressed in terms of effect direction and consistency. Record-level comparisons (28/321 = 8.7% vs. 4/147 = 2.7%, Fisher $p = 0.017$) are considered pseudo replicates due to interdependence among records and are provided only as diagnostic reference, not as primary inference.

### ***C.6 Sensitivity Analysis***

Joint scenario pairing analysis: On 8 shared scenarios, C2 had an over-privilege rate of 7.5% compared to P's 2.6%, with Cliff $\delta = 0.27$ and Wilcoxon $p = 0.375$, indicating insufficient power to conclude equivalence or significant difference. At the scenario level, overall comparison yielded Cliff $\delta = 0.09$ and Mann-Whitney $p = 0.659$. At the behavioral level, C2 and P had rejection rates of 99.1% and 99.3%, respectively (Fisher $p = 1.000$); both were significantly different from C1 ($p = 0.0002$, 0.0058), suggesting that agent self-test and code gating are comparable and complementary in their ability to intercept at the behavioral level.

Run-level validation as sensitivity reference (n=16–20): Using C1 without images as baseline, P recursive showed $p(Holm)=0.0028$ and Cliff $\delta=-1.0$ on outdated result leakage rate (ORR); C2 full re-calculation yielded $p(Holm)=0.0057$ and $\delta=-1.0$; invalidation precision was 1.0 for both P/C3 (no false invalidations). Run-level analysis units are non-independent and provided solely for supporting evidence.

Table C5 E3 Obsolete Leakage and Failure Recall for Each Change Type

| Change type | Outdated Results Leakage Rate ORR | Failure recall rate IR | Note |
| --- | --- | --- | --- |
| Speed n | 0 | 0.941 | Outdated transmission has been completely blocked |
| Number of teeth z | 0.273 | 0.296 | 12 values leaked, residual leakage present |
| Power P | Pending | Pending | The ledger has not yet been consolidated. |
| Gear ratio i | Pending | Pending | The ledger has not yet been consolidated. |
| Modulus m | Pending | Pending | The ledger has not yet been consolidated. |

### ***C.8 Annotation Protocol and E1 Descriptive Values***

Gold standard annotation protocol: Two mechanical engineers independently annotated the outcomes; only when the annotation consistency $\kappa \geq 0.8$ was the batch of annotations accepted as the gold standard. The descriptive results for E1 knowledge retrieval were: keyword search MRR = 0.5848, P@1 = 0.5375; RAG retrieval MRR = 0.2181, P@1 = 0.1750 (each with 100 queries, results determined to have no variance).

# Appendix D Engineering Case Details

This appendix provides design inputs, analytical formulas, verification results, comparisons between analytical and finite element methods, contact and stiffness criteria, implementation details, and a list of engineering documentation for two CAD–CAE closed-loop case studies. The main text retains only the mechanism functions, key modeling aspects, and result figures; detailed information is provided in this appendix.

## ***D.1 Case 1: High-speed Shaft***

### *D.1.1 Design Input*

Geometric interface: Motor-side extension φ28k6, 60 mm long, with an A-type flat key 8×7×40; oil seal seat φ30h8, 10 mm wide; gear housing φ45k6, 56 mm long, with a flat key 14×9×50 (gear bore φ45H7 already machined); two 6307/C3 bearings mounted on the φ35 journal. Total length 312±0.5 mm, bearing span 202±0.2 mm.

Load and Material: Torque $T = 98$ N·m, rotational speed $n = 1460$ r/min; tangential force $Ft = 3200$ N, radial force $Fr = 1300$ N, axial force $Fa = 900$ N, all acting at the midpoint of the gear housing. Material: 40Cr quenched and tempered, $σb = 750$ MPa, $σs = 550$ MPa, $E = 206$ GPa, surface hardness HRC 45–50.

Allowable criteria: safety factor $S \geq 1.5$; deflection $\leq 0.02$ mm; angular deflection $\leq 0.001$ rad; bearing life $L10h \geq 12,000$ h.

### *D.1.2 List of Parsing Formulas*

① Support reactions and bending moments at three critical sections: simply supported beam model considering the moment formed by axial forces;

② Keyway bending section modulus: $W_{key}=\frac{\pi d^3}{32}-\frac{bt(d-t)^2}{2d}$;

③ Combined bending and torsional stress: $\sigma_{ca}=\frac{\sqrt{M^2+(\alpha T)^2}}{W}$, where the equivalent coefficient $\alpha = 0.6$;

④ Key's compressive strength and shear strength;

⑤ Five cross-sectional fatigue safety factors: $S=\frac{S_\sigma S_\tau}{\sqrt{S\sigma^2+S_\tau^2}}$, with $K\sigma = 1.9–2.0$, $\varepsilon = 0.78–0.89$, $\beta = 1.0$;

⑥ Tapered shaft EI(x) deflection by unit load method;

⑦ Axial dimension chain: $\Sigma L = 312$ mm;

⑧ Bearing life: $L_{10h}=\frac{10^6}{60n}(\frac{Cr}{P})^3$.

### *D.1.3 Analytical Verification and Analytical-FEA Comparison*

Table D1 Case 1 Analysis and Verification Results (Ten Items)

| Verification item | Location | Parse value | Guidelines | Margin |
| --- | --- | --- | --- | --- |
| Combination σ | Keyway for gear φ45 | 24.84 MPa | ≤70 MPa | 64.5% |
| Combination σ | Shaft with φ40 | 23.16 MPa | ≤70 MPa | 66.9% |
| Combination σ | Shoulder diameter φ40 | 18.91 MPa | ≤70 MPa | 73.0% |
| Combination σ | External keyway φ28 (pure torsion) | 32.20 MPa | ≤70 MPa | 54.0% |
| Key squeezing | φ28 key 8×7 | 62.5 MPa | ≤100 MPa | 37.5% |
| Key shear | φ28 key 8×7 | 27.3 MPa | ≤90 MPa | 69.6% |
| Key squeezing | φ45 key 14×9 | 26.9 MPa | ≤100 MPa | 73.1% |
| Fatigue $S_{min}$ (net section) | Keyway for gear φ45 | 5.42 | ≥1.5 | — |
| Gear housing deflection | x=108 mm | 0.0189 mm | ≤0.02 mm | 5.3% |
| Bearing L | Left (fixed) / Right (floating) | 15870/38390 h | ≥12000 h | — |

Table D2 Comparison of Case 1 Analytical Values and FEA Results

| Quantity | Parse value | ANSYS FEA | Deviation | Explanation |
| --- | --- | --- | --- | --- |

| Quantity | Parse value | ANSYS FEA | Deviation | Explanation |
| --- | --- | --- | --- | --- |
| Maximum von Mises stress in gear keyway | 24.84 MPa | 30.01 MPa | +20.8% | FEA captures stress concentration at the keyway end; all below 30% threshold |
| Stress at the relief groove cross-section (φ39) | 22.85 MPa (fatigue range) | 14.00 MPa (static von Mises) | Not applicable | Different magnitudes (Kσ=1.9 fatigue range relative to static vM); analytical conservative |
| Gear housing deflection | 0.0189 mm | 0.0123 mm | −35.0% | Simply supported assumption is conservative; FEA includes bearing/shoulder stiffness |
| Peak static safety factor | 22.1 ($\sigma_s/\sigma_{ca}$) | 18.3 ($\sigma_s/\sigma_{FEA}$) | — | Mean > 1.5 |

### *D.1.4 Implementation Details*

Table D5 Case 1 Engineering Document List

| class | File (relative to test\1) | Size | Instructions |
| --- | --- | --- | --- |
| Parametric parts | 1.ipt | 326 KB | Inventor part |
| Neutral format | 1.stp | 135 KB | STEP geometry |
| Workbench Project | 1.wbpj | 59 KB | Engineering Analysis |
| Result file | $1_f$iles\... \MECH\file.rst | 8 MB | Solution results |
| Log of the solution process | solve.out | 31 KB | Including version and scale |
| Solve input | ds.dat | 2.8 MB | MAPDL input |
| Analysis Report | CAERep.xml | 17 KB | Structural analysis record |
| Analyze the data base | SYS-1.mechdb | 7.5 MB | Mechanical data base |
| Historical Version | OldVersions\1.0001.ipt | 236 KB | Modeling History |

Model size (solve.out): 21,969 nodes (result nodes: 21,968), 13,279 elements, i ncluding 12,566 SOLID187 solid elements and 712 contact elements; solved using a 4-core distributed solver with PCG convergence.

## ***D.2 Case 2: Single-Stage Cylindrical Gear Reducer***

### *D.2.1 Task Background and Design Inputs*

The working machine is a belt conveyor: the effective tension of the belt $F = 1800$ N, belt speed $v = 1.8$ m/s, roller diameter $D = 300$ mm; designed service life of 10 years, operating 300 days per year, two shifts per day, 8 hours per shift; power supply 380/220 V. Select Y112M-4 motor (4 kW, full load speed 1440 r/min); Type A V-belt drive, select pulleys 400/100 based on iv = 4.19 (actual ratio 4.00); reducer gear ratio $i = 3$. Design includes chain covering motor, V-belt, gears, two shafts, bearings, keys, couplings, lubrication, and housing; detailed design focuses on high-speed integral gear shaft, low-speed shaft, low-speed large gear, and specified key, while the rest are treated as interfaces and supports. The frame has a total of Nfrozen = 61 frozen ledger parameters.

### *D.2.2 Transmission Chain Design Results*

Table D3 Case 2 Drive Train Design Results (Eight Subsystems)

| Subsystem | Key Results |
| --- | --- |
| Motor and Kinematics | Y112M-4, 4 kW, 1440 rpm; overall efficiency$_a$ $\eta = 0.876$; high-speed shaft $P = 3.55$ kW, $n = 343.7$ rpm, $T = 98.65$ N·m; low-speed shaft $P = 3.44$ kW, $n = 114.6$ rpm, $T = 286.8$ N·m |
| V-belt drive | Type A, 3 strands, $L_d = 1940$ mm; $d_{d1} = 100$, $d_{d2} = 400$ mm; $v = 7.54$ m/s; wrap angle 149.0°; initial tension $F_0 = 146.4$ N; bearing pressure force $F_p = 846.7$ N |

| Subsystem | Key Results |
| --- | --- |
| Gear | $m=2.5$, $z_1=24$, $z_2=73$, $d_1=60$, $d_2=182.5$, $a=121.25$ mm; pinion made of 40Cr steel, gear made of 45 steel with quenching and tempering;$_{F1}$ $\sigma=144.8 \le 454.7$,$_{F2}$ $\sigma=135.7 \le 368.0$ MPa; $[_H\sigma]=589$ MPa; $v=1.08$ m/s (grade 7 accuracy, oil bath) |
| High-speed shaft (integral gear shaft) | 40Cr quenched and tempered; $d_{min}=23.6 \rightarrow \varphi 24$; shaft sections $\varphi 24/27/30/35/65/35/30$;$_{ca}$ $\sigma=3.72$ MPa; tapered roller bearing 30306 ($C_r=59$ kN), $L_{10h}=463,721$ h |
| Low-speed shaft | 45 steel quenched and tempered; $d_{min}=33.6 \rightarrow \varphi 35$; shaft sections $\varphi 35/37/40/46/52/40$;$_{ca}$ $\sigma=19.94$ MPa; tapered roller bearing 30308 ($C_r=90.8$ kN), $L_{10h}=2.33 \times 10^{76}$ h |
| Key | Three flat key compressive stresses: 73.4/68.3/106.6 MPa, all $\le 150$ MPa |
| Coupling | LX3 Elastic Pin Coupling (GB/T 5014-2017); $T_c=369.6<1250$ N·m; $n=114.6<4750$ r/min |
| Enclosure | HT200 split type, wall thickness $\delta = 8$ mm; bolts M22 (foot), M20 (bearing side), M12 (cover seat), M10 (end cover) |

### *D.2.3 Analysis – CAE Comparison*

Table D4 Comparison of Case 2 Analysis Results with ANSYS CAE Results (Six Items)

| Quantity | Location | Parse value | ANSYS FEA | Criterion | Judgment (Evidence Level g3) |
| --- | --- | --- | --- | --- | --- |

| Quantity | Location | Parse value | ANSYS FEA | Criterion | Judgment (Evidence Level g3) |
| --- | --- | --- | --- | --- | --- |
| Maximum vM in the tooth surface contact zone | Engagement contact zone | Calculate $d_{1t}$ = 54.19 mm based$_H$ on $\sigma \leq [_H\sigma]$ | 186.67 MPa | The contact criterion is $p_0 \leq [\sigma]_H$; vM is used only for yield screening. | Qualification: 186.67 < weaker component yield (45 steel 355, 40Cr 785), no plastic flow; FEA contact term not used as evidence, release after analytical closure |
| Root bending stress σ | Pinion root | 144.8 MPa | — | $\leq[\sigma_F]$ = 454.7 MPa | Pass (Daxu used 31.8%), released |
| Maximum total deformation | High-speed shaft extension end (pulley mounting section) | — | 0.054507 mm | [y] = (0.0003~0.0005)L, L=98.4 → 0.0295~0.0492 mm | Exceeding limit: 10.8% above the upper threshold (1.85 times the lower limit), suspended |
| High-speed shaft assembly σ | High-speed shaft critical section | 3.72 MPa | 3.4693 MPa | ≤70 MPa | PASS, -6.7%, only reached 5.0% allowable, released |
| Low-speed shaft assembly σ | Low-speed shaft critical section | 19.94 MPa | 17.346 MPa | ≤60 MPa | PASS, -13.0%, reached 28.9% of allowable limit, released |

| Quantity | Location | Parse value | ANSYS FEA | Criterion | Judgment (Evidence Level g3) |
| --- | --- | --- | --- | --- | --- |
| Low-speed shaft gear key squeeze | Key 14×9 | 106.6 MPa | 72.316 MPa | ≤150 MPa | PASS, -32.2%, reached 48.2% allowable, released |

Model scale verification: The result node table contains 48,201 result nodes (consistent with the main text); the solver statistics in solve.out show 48,203 nodes (including 2 internal pilot nodes) and 26,586 elements, of which 25,646 are SOLID187 solid elements and 1,835 are contact/target elements (with 940 included in the solver matrix). This matches the "48,201 nodes / 25,646 elements" mentioned in the main text, corresponding to the number of result nodes and structural solid elements.

### *D.2.4 Contact Strength Aperture Description*

The contact strength criterion compares the maximum Hertz contact pressure $p0$ with the allowable contact stress $[\sigma H]$ (for the large gear made of 45 steel, $[\sigma H2]=589$ MPa; for the small gear made of 40Cr, $[\sigma H1]=682.5$ MPa), whereas the FEA-retrieved value of 186.67 MPa corresponds to von Mises stress. The subsurface maximum von Mises stress is approximately $(0.5–0.6)p0$; directly comparing von Mises stress with $[\sigma H]$ would be overly conservative and thus only suitable for qualitative screening of yielding. There is a scope difference between the probe value of 186.67 MPa and the maximum nodal value across the full model of 156.12 MPa; therefore, the larger value is taken as the upper bound for screening.

This bridge analysis is a linear static study with non-iterative contact, and the Contact Tool Pressure readback is zero, making it impossible to obtain $p0$ from FEA.

Therefore, the contact term is downgraded to a qualitative criterion: 186.67 MPa is less than the yield strengths of both components, indicating no plastic flow in the contact zone. The contact strength is instead evaluated by analytical path closure—Section 4.2 back-calculates $d1t = 54.19$ mm based on contact fatigue, and Section 4.4 shows tooth root bending stress $σF1 = 144.8$ MPa $≤ 454.7$ MPa. Extracting $p0$ from FEA is left for future work.

### *D.2.5 End Extension Stiffness Criterion and Suspension*

With P1's $L = 98.4$ mm, substituting into the general-purpose shaft deflection criterion $[y] = (0.0003–0.0005)L$ gives $[y] = 0.0295–0.0492$ mm. The FEA total deformation at the cantilever end is 0.054507 mm, exceeding the upper limit of 0.0492 mm by approximately 10.8% (1.85 times the lower limit), resulting in an over-limit classification. The criterion "$(0.01–0.03)mn = 0.025–0.075$ mm" applies to gear meshing locations (mid-span between two bearings) and is not applicable to the cantilever end; therefore, it must not be used here.

In engineering terms, this over-limit condition arises from the long cantilever of the pulley. The analytical design only verified bending and torsional strength ($σca = 3.72$ MPa) without stiffness check, so FEA revealed the overlooked deficiency in cantilever stiffness during the analytical phase. The impact is limited to misalignment and runout at the extended end of the pulley; however, gear meshing occurs at mid-span, where deformation magnitude is significantly smaller than at the cantilever tip, thus not affecting the three strength criteria, which remain PASS. Following the principle of separating result level from evidence level, this g3 item is suspended and not appro ved for release until recalculated after shortening the cantilever, increasing the diameter of the extended section, or relocating the support. In summary, Case 2 represents partial approval—four strength criteria PASS, contact strength analytically closed, but one cantilever stiffness item suspended—rather than full clearance.

### *D.2.6 List of Engineering Documents*

Table D6 Case 2 Engineering Document List

| class | File (relative to test\reducer) | Size | Instructions |
| --- | --- | --- | --- |
| Assembly | assemble.iam/assemble.stp | 560 KB/2.7 MB | Main Assembly and STEP |
| Assembly | $assemble_1$.iam/$assemble_1$.stp | 442 KB/2.2 MB | Assembly version |
| Workbench Project | reducer.wbpj | 47 KB | Engineering Analysis |
| Parametric parts | High-speed shaft.ipt | 399 KB | Complete gear shaft |
| Parametric parts | Low-speed shaft.ipt | 266 KB | — |
| Parametric parts | Low-speed large gear.ipt | 712 KB | — |
| Parametric parts | Box Base.ipt / Box Lid.ipt | 376/284 KB | Enclosure |
| Subassembly | Gear.iam; Bearing1/Bearing2/KeyConnection1.iam | 166; 142/144/98 KB | Design accelerator components |
| Result node export | Total Deformation.txt / Equivalent Stress.txt | 878/772 KB | Node-by-node results table |
| Result file | reducerfiles\... \MECH\file.rst | 17 MB | Solution results |

| class | File (relative to test\reducer) | Size | Instructions |
| --- | --- | --- | --- |
| Log/Input | solve.out/ds.dat | 46/6.1 MB | Version, scale, and input |
| Analyze the data base | SYS.mechdb | 9.3 MB | Mechanical data base |